\documentclass[preprint,12pt,authoryear]{elsarticle}

\usepackage{amsmath,amssymb,bm}
\usepackage{booktabs,multirow,makecell,array}
\usepackage{graphicx}
\usepackage{caption}
\usepackage{placeins}
\usepackage{microtype}
\usepackage{newtxtext,newtxmath}
\usepackage{hyperref}
\usepackage{url}

\journal{Expert Systems with Applications}
\biboptions{authoryear,round}

\renewcommand{\arraystretch}{1.15}
\hypersetup{
  hidelinks,
  pdfauthor={Yue Zhang, Xingyu Chen, Jun Guo, Jingcai Guo, Yanchao Shi},
  pdftitle={TaskKernel-GNN: Adaptive Task-Kernel Graph Neural Networks for Scientific Dynamics}
}

\begin{document}

\begin{frontmatter}

\title{TaskKernel-GNN: Adaptive Task-Kernel Graph Neural Networks for Scientific Dynamics}

\author[aff1]{Yue Zhang\fnref{equal}}
\author[aff2]{Xingyu Chen\fnref{equal}}
\author[aff1,aff3]{Jun Guo\corref{corresponding}}
\author[aff4]{Jingcai Guo}
\author[aff5]{Yanchao Shi}

\fntext[equal]{Yue Zhang and Xingyu Chen contributed equally to this work and share first authorship.}
\cortext[corresponding]{Corresponding author.}

\address[aff1]{College of Applied Mathematics, Chengdu University of Information Technology, Chengdu 610225, China}
\address[aff2]{School of Software Engineering, Chengdu University of Information Technology, Chengdu 610225, China}
\address[aff3]{Key Laboratory of Mathematical Meteorology, Chengdu University of Information Technology, Chengdu 610225, China}
\address[aff4]{Department of Computing, Hong Kong Polytechnic University}
\address[aff5]{School of Sciences, Southwest Petroleum University, Chengdu 610500, China}

\begin{abstract}
Scientific dynamical systems often contain mechanisms that are partly known, such as diffusion, local reactions, and particle interactions, while their relative contributions and unmodeled components must be learned from data. We propose TaskKernel-GNN, which represents known local mechanisms as parameterized candidate task kernels and adds neural kernels to compensate for dynamics outside the prior library. Independent mixture weights are learned for message generation and node update, separating inter-node interactions from local responses. Candidate analytical kernels are calibrated using fixed root-mean-square scales estimated from training data. We evaluate the model on two-dimensional reaction--diffusion dynamics, three-dimensional cardiac electrophysiology, and molecular energy and force prediction. In the in-distribution PDEBench test, relative to the strongest baseline for each structural metric, TaskKernel-GNN reduces the deviations of the final-step amplitude and gradient-norm ratios from the ideal value of one by 69.3\% and 83.9\%, respectively. In openCARP fine-mesh extrapolation, it reduces local-activation-time mean absolute error by about 85\% relative to MeshGraphNet on jointly activated nodes. On entirely unseen ISO17 molecules, it reduces mean absolute error in atomic force components by 11.3\% relative to PaiNN. Controlled ablations further show that neural completion lowers rollout error when candidate mechanisms are incomplete and 4, 16, or 64 training trajectories are available, whereas error increases with only one trajectory. TaskKernel-GNN therefore provides a unified framework for grey-box scientific dynamics in which useful but incomplete priors can be combined with data-driven compensation.Code is available at \url{https://github.com/CXY0112/TaskKernel-GNN.}.
\end{abstract}


\end{frontmatter}

\section{Introduction}
\label{sec:introduction}

Graph structures arise naturally in spatial discretizations of partial differential equations (PDEs), cardiac electrophysiology, molecular interactions, and many-body dynamics. Although these systems differ physically, their state evolution is commonly governed by two coupled local processes. The first describes interactions between neighboring cells, particles, or atoms, including diffusion, flux transport, mechanical forces, and bonded or non-bonded atomic interactions. The second describes local node responses, such as chemical reactions, dissipation, external forcing, time integration, and state transitions. These processes map naturally to message generation with neighborhood aggregation and to node update in a graph neural network (GNN). GNNs and neural operators are therefore widely used as surrogates for scientific dynamics because they can process irregular meshes, variable connectivity, and multiscale discretizations \citep{pfaff2020learning,brandstetter2022message,schutt2017schnet,cho2025irregularpde,li2025heterogeneous}. MeshGraphNet recursively advances states on mesh graphs, MP-PDE casts local PDE evolution as message passing, and FNO, GNO, and U-Net learn field-to-field maps through Fourier integration, graph-kernel integration, and multiscale grid convolutions, respectively \citep{pfaff2020learning,brandstetter2022message,li2020fourier,li2020neural,ronneberger2015u}. Graph U-Nets have also been used for mesh-agnostic forecasting of unsteady flows on unseen meshes \citep{yang2026mesh}. Recent journal studies extend mesh-based learning with finite-element-inspired graph encoders, physics-informed graph networks, and adaptive receptive fields, while extended Fourier operators address parametric PDEs on general geometries \citep{lu2026fegraph,liu2025pignn,gao2025adaptive,sheng2025xfno}.

Most general-purpose data-driven models nevertheless use black-box networks to parameterize both inter-node interactions and state updates. They must relearn partly known structures, such as diffusion, anisotropic conduction, and distance decay, from limited samples. Their implicit interactions can consequently become coupled to the training mesh, topology, and state distribution. Changes in mesh resolution, graph size, forcing, molecular identity, or physical parameters can then degrade out-of-distribution (OOD) performance. Geometry-aware graph digital twins have demonstrated transfer of coupled transport models to unseen geometries \citep{nazari2026geometry}; such geometry transfer is related to, but distinct from, the mesh-refinement tests considered here. In autoregressive dynamical prediction, one-step errors also accumulate and may cause propagation drift, amplitude dissipation, nonphysical oscillations, or divergence \citep{brandstetter2022message,mo2025spatiotemporal,xiao2025diffusion}. Spectral and operator-learning models provide global representations, but global bases alone do not explicitly encode particular local interactions; recent wavelet and physics-guided operator designs instead combine multiscale or state-space representations with PDE structure \citep{tripura2025wavelet,guo2026pgmno}. Extended Fourier operators and physics-informed Fourier operators further address geometric transfer and constrained structural response prediction \citep{sheng2025xfno,vo2025pifno}. Direct neural surrogates for transmembrane-voltage propagation are still reported primarily in conference venues \citep{morier2025learning,tran2026physics,zolotarev2025opencarp,lydon2025physics}, while recent journal work has used physics-informed networks for rapid and physiologically constrained cardiac-function estimation \citep{wu2025cardiacpinn}. Continuous-filter and rotation-equivariant message passing remain the original sources for the molecular baselines used here \citep{schutt2017schnet,schutt2021equivariant,satorras2021n}; more recent journal studies have explored transferable force fields, multiscale molecular graphs, and consistency regularization \citep{kovacs2025mace,xie2025forcefield,li2025mof,chen2025pscg,han2025consistency}. Edge-local frames have also been used to conserve linear and angular momentum in many-body dynamics \citep{sharma2025dynami}, and equivariant graph simulators exploit geometric symmetries in granular-flow interactions \citep{huang2026equivariant}. These advances improve temporal parameterization, conservation, or geometric equivariance, but rarely address how several candidate local mechanisms can be decomposed and combined within a common message-passing model.

Local mechanisms in scientific dynamics are often only partly known. Diffusion and flux can be described through state differences and spatial scales; anisotropic conduction depends on edge directions and material axes; gravity, elasticity, and damping admit parameterized analytical forms; and molecular interactions depend on atom types, distances, and local geometry. Physics--data hybrid methods inject such knowledge through strong-form residuals, finite-element-inspired graph representations, or physics-informed operators \citep{karniadakis2021physics,willard2022integrating,lu2026fegraph,liu2025pignn,vo2025pifno}. Physics-guided response models have also encoded directional periodicity and physical coupling directly in the input representation while quantifying uncertainty \citep{guo2026physics}; this is an input-level prior rather than a message-kernel construction. Graph inductive bias can widen the robust optimization regime of physics-informed networks \citep{chen2026enhancing}, while neural residuals and grey-box digital twins learn unresolved processes around a physics core \citep{gorpinich2026bridging,shaheen2026semi,zhang2025residual,xiang2025implicit}. Other recent journal studies use adversarial learning for PDE discovery or architectures tailored to moving-boundary problems \citep{wang2025pdeganet,malla2025moving}. Mixture-of-experts operator models can route among specialized predictors \citep{huang2026moe}, and neural-symbolic reasoning can organize domain knowledge into composable computational paths \citep{chen2026kg}. In molecular representation learning, multiscale and multiconformation features with scaffold-guided contrastive learning have improved property prediction \citep{dong2026msmcnn,chen2025pscg}. These developments motivate a more general question: when priors are partial and several mechanisms are plausible, how can a model select compatible local interactions, separate their roles in message generation and node update, and compensate for dynamics not covered by the candidates?

We address this question with the Task Kernel Graph Neural Network (TaskKernel-GNN). Potential local laws are encapsulated as structured candidate task kernels with a common local interface, and multilayer perceptron (MLP) kernels compensate for unmodeled dynamics. Structured kernels use local variables such as node states, state differences, relative coordinates, distances, and directions to represent diffusion, reaction, directional conduction, or mechanical interaction. Their response shapes are controlled by analytical parameters or learnable continuous filters. TaskKernel-GNN learns independent candidate mixtures for message generation and node update, explicitly separating how nodes interact from how a node responds after aggregation. Because analytical candidates can initially have very different magnitudes, fixed root-mean-square (RMS) reference scales are estimated from representative training states. Temperature-controlled Softmax gates then mix calibrated candidates. The resulting framework lets task knowledge define the candidate family, training data determine kernel parameters and mixture weights, and neural kernels represent residual dynamics.

We evaluate TaskKernel-GNN on controlled systems and three scientific benchmarks: two-dimensional reaction--diffusion dynamics from PDEBench, three-dimensional cardiac propagation from openCARP, and molecular energy and force prediction on ISO17 \citep{schutt2017schnet,takamoto2022pdebench,plank2021opencarp}. The controlled studies test correct-mechanism identification, distractor robustness, missing dominant priors, graph reaction--diffusion, and mixed many-body interactions. Across the benchmarks, we evaluate in-distribution (ID) prediction and transfer across mesh resolution, forcing, and molecular identity. The results show competitive accuracy with limited data, retention of reaction--diffusion patterns over long rollouts, and effective fine-mesh cardiac and cross-molecule transfer. The ablations also delimit the method: analytical kernels matching the generator outperform an MLP-only model at the tested budgets of 1, 4, 16, and 64 trajectories; neural kernels help incomplete libraries at budgets of 4, 16, and 64 trajectories but increase test error with one trajectory; fine-mesh PDEBench rollouts remain seed-sensitive; and minimal physics models can outperform a full multi-kernel model when the true mechanism is completely known. The principal use case is therefore not the replacement of exact physics or specialized equivariant architectures, but learning a balance between structured inductive bias and data-driven flexibility when prior knowledge is useful yet incomplete.

The main contributions are:
\begin{enumerate}
    \item We introduce TaskKernel-GNN, which integrates parameterized local mechanisms and neural compensation into a common message generation--neighborhood aggregation--node update architecture for partially known scientific dynamics.
    \item We develop independent two-stage kernel mixtures, calibration using fixed RMS scales estimated from training data, and temperature-controlled Softmax gates for normalized candidate combination.
    \item We combine controlled systems with reaction--diffusion, cardiac, and molecular benchmarks to characterize small-data learning, long autoregressive rollout, OOD transfer, and the boundaries between correct, missing, and neural mechanisms.
\end{enumerate}

Upon acceptance, we will provide a link to the repository containing the core implementation of TaskKernel-GNN.

\section{Method}

\subsection{Problem formulation}
\label{sec:tk-problem}

We study how interaction laws and local evolution laws can be incorporated into a GNN. For a given task, the graph specifies which nodes can interact, task knowledge specifies plausible functional forms for these interactions and local responses, and training data determine unknown parameters and combinations.

Let the graph at discrete time $t$ be
\begin{equation}
\label{eq:tk-graph}
\mathcal G^t=(\mathcal V,\mathcal E^t),
\end{equation}
where $\mathcal V$ is the node set and $\mathcal E^t$ is the directed edge set. Node identities and the number of nodes remain fixed during one prediction, with $N=|\mathcal V|$, although different samples may contain different numbers of nodes. The edge from node $j$ to node $i$ is denoted by $(j,i)$ and has attributes $\mathbf e_{ji}^t$. The physical state of node $i$ is $\mathbf x_i^t\in\mathbb R^{d_x}$, and $\mathbf X^t\in\mathbb R^{N\times d_x}$ collects all node states. Additional conditions, such as masses, material properties, and known parameters, are denoted collectively by $\mathbf z^t$.

For trajectory prediction, the objective is a one-step evolution map
\begin{equation}
\label{eq:tk-one-step}
\widehat{\mathbf X}^{t+1}=\Phi_\Theta(\mathbf X^t,\mathcal G^t,\mathbf z^t),
\end{equation}
where $t+1$ denotes the state after the task-specific interval $\Delta t$ and $\Theta$ contains all learnable parameters. The state must contain the information needed for the next step: concentration or voltage may suffice for first-order reaction--diffusion systems, whereas second-order mechanics requires both position and velocity. Long-horizon predictions recursively reuse the same map:
\begin{equation}
\label{eq:tk-rollout}
\widehat{\mathbf X}^{t+s}=\Phi_\Theta\!\left(
\widehat{\mathbf X}^{t+s-1},
\widehat{\mathcal G}^{t+s-1},
\widehat{\mathbf z}^{t+s-1}
\right),\qquad s=1,\ldots,S,
\end{equation}
with $\widehat{\mathbf X}^{t}=\mathbf X^t$. Geometry remains fixed on a stationary mesh. For a moving graph, connectivity, distances, and other state-dependent quantities are recomputed from predicted states; fixed context and known forcing are supplied by the task.

\subsection{TaskKernel-GNN architecture}
\label{sec:tk-overview}

TaskKernel-GNN decomposes a node update into message generation, neighborhood aggregation, and node update:
\begin{equation}
\label{eq:tk-pipeline}
\text{message generation}\;\longrightarrow\;\text{neighborhood aggregation}\;\longrightarrow\;\text{node update}.
\end{equation}
Message generation specifies how nodes interact, whereas node update specifies how a node responds to aggregated input. In a reaction--diffusion system, for example, messages describe spatial propagation and the update combines propagation with local reaction. Separating the stages allows their priors to be used independently.

For each task, we construct a message-kernel library and an update-kernel library:
\begin{equation}
\label{eq:tk-libraries}
\mathcal B_{\mathrm{msg}}=\{K_{\mathrm{msg}}^{(1)},\ldots,K_{\mathrm{msg}}^{(P)}\},
\qquad
\mathcal B_{\mathrm{upd}}=\{K_{\mathrm{upd}}^{(1)},\ldots,K_{\mathrm{upd}}^{(Q)}\}.
\end{equation}
Here, a kernel is a local function or operator with a common input--output interface; positive definiteness in the conventional kernel-method sense is not required. A candidate may be analytical, a structured parameterized function, or an MLP. Both libraries may include MLP kernels to represent interactions or local changes not covered by the structured candidates.

Each stage learns two distinct quantities. A \textbf{kernel configuration} determines how one candidate is computed, while a \textbf{mixture weight} determines how candidates participate together. We use $c_1$ and $c_2$ for the message and update configurations, with $c_1^{(p)}$ and $c_2^{(q)}$ denoting individual candidates, and $a$ and $b$ for their mixture weights.

\begin{table}[htbp]
\centering
\caption{Roles of kernel configurations and mixture weights.}
\label{tab:tk-configuration}
\renewcommand{\arraystretch}{1.3}
\begin{tabular}{@{}p{0.16\linewidth}p{0.42\linewidth}p{\dimexpr0.42\linewidth-4\tabcolsep\relax}@{}}
\toprule
Stage & Role of kernel configuration & Role of mixture weight \\
\midrule
Message generation & $c_1$ specifies within-kernel parameters such as diffusivity and distance bandwidth & $a$ specifies the mixture proportions of candidate messages \\
Node update & $c_2$ specifies within-kernel parameters such as reaction rates and damping & $b$ specifies the mixture proportions of candidate increments \\
\bottomrule
\end{tabular}
\end{table}

Candidates in one stage must have identical dimensions and compatible semantics. In physical state space they must also have compatible units; in latent space they must share a feature interface.

Let $\overline K$ denote a candidate after scale handling. One TaskKernel-GNN layer is
\begin{equation}
\label{eq:tk-layer}
\begin{aligned}
\mathbf m_{ji}^{(\ell)}
&=\sum_{p=1}^{P}a_p\,
\overline K_{\mathrm{msg}}^{(p)}\!\left(
\mathbf h_i^{(\ell)},\mathbf h_j^{(\ell)},\mathbf e_{ji};
c_1^{(p)},\mathbf z\right),\\
\mathbf M_i^{(\ell)}
&=\operatorname*{AGG}_{j\in\mathcal N(i)}\mathbf m_{ji}^{(\ell)},\\
\mathbf h_i^{(\ell+1)}
&=\mathbf h_i^{(\ell)}
+\sum_{q=1}^{Q}b_q\,
\overline K_{\mathrm{upd}}^{(q)}\!\left(
\mathbf h_i^{(\ell)},\mathbf M_i^{(\ell)};
c_2^{(q)},\mathbf z\right),
\end{aligned}
\end{equation}
where $a_p\ge0$, $\sum_p a_p=1$, $b_q\ge0$, and $\sum_q b_q=1$. The aggregation is a sum or mean according to the task discretization. Writing the layer as $\Psi_{\Theta_\ell}$ gives
\begin{equation}
\label{eq:tk-layers}
\mathbf H^{(\ell+1)}=\Psi_{\Theta_\ell}(\mathbf H^{(\ell)},\mathcal G,\mathbf z),
\qquad \ell=0,\ldots,L-1.
\end{equation}

\subsection{Message generation and node update}
\label{sec:tk-functions}
\label{sec:tk-message}

A message kernel defines the local interaction between two connected nodes:
\begin{equation}
\label{eq:tk-message}
\widehat{\mathbf m}_{ji,p}^{(\ell)}
=K_{\mathrm{msg}}^{(p)}\!\left(
\mathbf h_i^{(\ell)},\mathbf h_j^{(\ell)},\mathbf e_{ji};
c_1^{(p)},\mathbf z\right).
\end{equation}
Here $\widehat{\mathbf m}_{ji,p}^{(\ell)}\in\mathbb R^{d_m}$ is candidate message $p$, and $c_1^{(p)}$ controls its form and parameters. Task knowledge enters through the candidate structure. Scalar diffusion, for example, can use $D w_{ji}(u_j-u_i)$ or a distance-modulated form $D'\exp(-\beta d_{ji}^2)(u_j-u_i)$. The former uses a discrete graph weight; the latter adjusts interaction range through distance decay. Task-specific implementations include compatible discretization factors.

The message library is constructed for the task. Propagation tasks use fluxes or rates of change, mechanical tasks use force vectors, and molecular tasks can use distance-conditioned continuous filters. Candidates are evaluated on edges, calibrated, and mixed to form the final message.

\label{sec:tk-update}
An update kernel determines how a node changes from its own state and aggregate input:
\begin{equation}
\label{eq:tk-update}
\Delta\widehat{\mathbf h}_{i,q}^{(\ell)}
=K_{\mathrm{upd}}^{(q)}\!\left(
\mathbf h_i^{(\ell)},\mathbf M_i^{(\ell)};
c_2^{(q)},\mathbf z\right).
\end{equation}
The candidate increment $\Delta\widehat{\mathbf h}_{i,q}^{(\ell)}\in\mathbb R^{d_h}$ is controlled by $c_2^{(q)}$. Every candidate outputs an increment that can be mixed and added to the current representation. For reaction--diffusion, an update can be $\Delta\widehat u_i=\Delta t[M_i+r(u_i;\rho)]$, where $M_i$ is the spatial rate and $r$ is a local reaction. Linear, polynomial, or logistic reaction functions form distinct candidates. Mechanical updates combine mass, position, velocity, and an integration rule. Latent feature updates need not assign physical time to every network layer.

\label{sec:tk-mlp}
To represent mechanisms outside the structured library, we include separate MLP kernels in the message and update stages. Their common interfaces are
\begin{equation}
\label{eq:tk-mlp}
\begin{aligned}
K_{\mathrm{msg}}^{(\mathrm{MLP})}
&=\mathcal D_{\mathcal G}^{(\mathrm{MLP})}
\!\left[f_\theta(\boldsymbol\zeta_{ji}^{(\ell)});
\mathbf h_i^{(\ell)},\mathbf h_j^{(\ell)},\mathbf e_{ji}\right],\\
K_{\mathrm{upd}}^{(\mathrm{MLP})}
&=g_\varphi(\mathbf h_i^{(\ell)},\mathbf M_i^{(\ell)},\mathbf z),
\end{aligned}
\end{equation}
where $f_\theta$ and $g_\varphi$ are MLPs, $\boldsymbol\zeta_{ji}^{(\ell)}$ contains continuous local features derived from node states, edge attributes, and task context, and the fixed adapter $\mathcal D_{\mathcal G}^{(\mathrm{MLP})}$ maps the message output to the common interface. It is the identity when no adaptation is required.

\subsection{Kernel configuration and adaptive combination}
\label{sec:tk-combination}

Combining several candidate kernels requires control of output scale, selection strength, and within-kernel parameters. An initially large candidate can mask other mechanisms; diffuse weights can retain irrelevant candidates; and overly early concentration can prevent useful candidates from learning. TaskKernel-GNN therefore combines fixed scale calibration, temperature-controlled gating, and constrained configurations so that candidates compete on comparable scales and task data determine their participation and effective strength.

\subsubsection{Calibration with fixed reference scales}
\label{sec:tk-calibration}

Kernels with compatible units may still differ substantially in magnitude because of their decay forms or parameter ranges. Direct mixing can then produce unequal numerical contributions even when gate weights are similar. We therefore optionally calibrate analytical candidates before learning the mixture. If task-specific candidates are already comparable, all multipliers are fixed to one.

Message and update candidates are calibrated separately. For messages, a small fixed support set $\mathcal D_{\mathrm{ref}}$ of representative training states is used to estimate the RMS response of analytical candidate $p$:
\begin{equation}
\label{eq:tk-message-rms}
s_{\mathrm{msg}}^{(p)}
=\sqrt{\mathbb E_{(j,i,\ell)\sim\mathcal D_{\mathrm{ref}}}
\left[\frac{1}{d_m}\left\|\widehat{\mathbf m}_{ji,p}^{(\ell)}\right\|_2^2\right]
+\varepsilon}.
\end{equation}
When calibration is enabled, an analytical reference candidate $p_0$ with clear task meaning defines
\begin{equation}
\label{eq:tk-message-calibration}
\gamma_{\mathrm{msg}}^{(p)}
=\operatorname{clip}\!\left(
\frac{s_{\mathrm{msg}}^{(p_0)}}{s_{\mathrm{msg}}^{(p)}},
\gamma_{\min},\gamma_{\max}\right),
\qquad
\overline{\mathbf m}_{ji,p}^{(\ell)}
=\gamma_{\mathrm{msg}}^{(p)}\widehat{\mathbf m}_{ji,p}^{(\ell)}.
\end{equation}
Here $d_m$ is the message dimension, $\varepsilon>0$ avoids division by zero, and clipping prevents excessive amplification of nearly zero responses.

If update calibration is enabled, the same construction is applied to $\Delta\widehat{\mathbf h}_{i,q}^{(\ell)}$, independently estimating $s_{\mathrm{upd}}^{(q)}$ with dimension $d_h$ and reference update candidate $q_0$:
\begin{equation}
\label{eq:tk-update-calibration}
\gamma_{\mathrm{upd}}^{(q)}
=\operatorname{clip}\!\left(
\frac{s_{\mathrm{upd}}^{(q_0)}}{s_{\mathrm{upd}}^{(q)}},
\gamma_{\min},\gamma_{\max}\right),
\qquad
\Delta\overline{\mathbf h}_{i,q}^{(\ell)}
=\gamma_{\mathrm{upd}}^{(q)}\Delta\widehat{\mathbf h}_{i,q}^{(\ell)}.
\end{equation}
Calibration multipliers are computed once from training data before optimization and then frozen for training, validation, and inference. This prevents test leakage and batch-dependent scales. Neural candidates are not amplified using the transient RMS of their random initialization; their multiplier is one in the corresponding experiments.

\subsubsection{Temperature-controlled suppression of weak candidates}
\label{sec:tk-gating}

After fixed calibration, learnable logits $\alpha_p$ and $\beta_q$ are assigned to message and update kernels. Temperature-controlled Softmax gates are computed over each library:
\begin{equation}
\label{eq:tk-gates}
a_p=\frac{\exp((\alpha_p-\alpha_{\max})/\tau_a)}
{\sum_{r=1}^{P}\exp((\alpha_r-\alpha_{\max})/\tau_a)},
\qquad
b_q=\frac{\exp((\beta_q-\beta_{\max})/\tau_b)}
{\sum_{r=1}^{Q}\exp((\beta_r-\beta_{\max})/\tau_b)}.
\end{equation}
Here $\alpha_{\max}=\max_r\alpha_r$ and $\beta_{\max}=\max_r\beta_r$ improve numerical conditioning, while $\tau_a,\tau_b>0$ control selection strength. Logits and kernel parameters are jointly optimized by the task loss. For two message candidates $p$ and $r$,
\begin{equation}
\label{eq:tk-gate-ratio}
\frac{a_p}{a_r}=\exp\!\left(\frac{\alpha_p-\alpha_r}{\tau_a}\right).
\end{equation}
Once training assigns a larger logit to a more useful candidate, a lower temperature amplifies that difference. The loss therefore learns relative suitability, while temperature controls concentration. Calibration and gating are complementary: calibration reduces initial scale bias, whereas gating distinguishes candidates after they have become comparable.

\subsubsection{Configurations, mixture proportions, and effective strength}
\label{sec:tk-strength}

After the fixed reference scale is established, the model still learns within-kernel parameters and mixture proportions. Known configurations may be prescribed, whereas unknown configurations are learned. Physically constrained parameters use transformations
\begin{equation}
\label{eq:tk-configuration}
c_1^{(p)}=T_1^{(p)}(\widetilde c_1^{(p)}),
\qquad
c_2^{(q)}=T_2^{(q)}(\widetilde c_2^{(q)}),
\end{equation}
where $T_1$ and $T_2$ enforce positivity or intervals, for example through Softplus. The basic model uses task-level parameters shared across edges and nodes. Explicitly heterogeneous problems could instead generate local configurations and weights with a lightweight network.

The effective analytical contributions are
\begin{equation}
\label{eq:tk-contribution}
\underbrace{a_p\gamma_{\mathrm{msg}}^{(p)}
K_{\mathrm{msg}}^{(p)}(\cdot;c_1^{(p)})}_{\text{effective message-kernel contribution}},
\qquad
\underbrace{b_q\gamma_{\mathrm{upd}}^{(q)}
K_{\mathrm{upd}}^{(q)}(\cdot;c_2^{(q)})}_{\text{effective update-kernel contribution}}.
\end{equation}
The three quantities have different roles: $\gamma$ corrects a pretraining reference scale, $a$ and $b$ control relative participation, and $c_1$ and $c_2$ control internal magnitude or shape. Because mixture weights sum to one, absolute strength is also carried by kernel configurations and base scales. Gate weights are therefore not the same as the numerical output contribution of a branch.

Known configurations and mixture proportions can be fixed without training. Prescribed weights remain nonnegative and sum to one; physically meaningful proportions are not modified with low-temperature gating. The same architecture can thus carry known mechanisms or learn configurations, mixtures, and MLP completion terms from data.

\section{Experiments}

We evaluate TaskKernel-GNN from three perspectives. First, we compare it with representative data-driven models on reaction--diffusion, cardiac electrophysiology, and molecular energy and force prediction. Second, we test OOD transfer across mesh resolution, system size, forcing, and molecular identity. Third, controlled systems and ablations isolate structured kernels, neural completion, and gated combination.

The experiments address four research questions (RQs):
\begin{itemize}
    \item \textbf{RQ1:} With limited training samples, can task kernels improve predictive accuracy and long-horizon rollout behavior?
    \item \textbf{RQ2:} Do local task kernels help transfer to new mesh resolutions, system sizes, forcing conditions, or molecular identities?
    \item \textbf{RQ3:} When the analytical candidate library is incomplete or contains distractors, can neural completion and gating combine mechanisms effectively?
    \item \textbf{RQ4:} When the true physics is completely and accurately known, do additional neural and redundant analytical kernels remain beneficial?
\end{itemize}

\subsection{Datasets and experimental setup}
\label{sec:datasets_and_setup}

We use three scientific tasks:
\begin{enumerate}
    \item \textbf{PDEBench two-dimensional reaction--diffusion} \citep{takamoto2022pdebench}. Two coupled state channels are governed by spatial diffusion and nonlinear local reactions. Only 16 trajectories on a $64\times64$ grid are used for training. Evaluation includes ID tests, temporal extrapolation (Temporal OOD), and transfer to a $128\times128$ grid (Mesh OOD). Metrics are mean squared error (MSE) over a 50-step rollout, the final-step amplitude ratio $R_{\mathrm{amp}}$, and the gradient-energy ratio $R_{\mathrm{grad}}$; ratios closer to one indicate better retention of amplitude and local gradients:
    \begin{equation}
        R_{\mathrm{amp}}=\frac{1}{d}\sum_{c=1}^{d}\frac{\operatorname{Std}(\widehat{\mathbf{Y}}_{c})}{\operatorname{Std}(\mathbf{Y}_{c})+\varepsilon},\qquad
        R_{\mathrm{grad}}=\frac{1}{d}\sum_{c=1}^{d}\frac{\left\|\nabla\widehat{\mathbf{Y}}_{c}\right\|_{F}}{\left\|\nabla\mathbf{Y}_{c}\right\|_{F}+\varepsilon}.
    \end{equation}
    Here $\widehat{\mathbf{Y}}_c$ and $\mathbf{Y}_c$ are the predicted and reference fields in channel $c$ at the final step, $d$ is the number of channels, $\operatorname{Std}(\cdot)$ is the spatial standard deviation, $\nabla$ is the gradient operator consistent with the original discretization, $\|\cdot\|_F$ is the Frobenius norm, and $\varepsilon$ prevents a zero denominator.
    \item \textbf{openCARP three-dimensional cardiac propagation} \citep{plank2021opencarp}. We use openCARP 20.0 with the public Niederer slab protocol and the ten Tusscher--Panfilov epicardial cell model. Parameter sweeps are simulated on a $20\times7\times3~\mathrm{mm}$ myocardial slab and then divided into training and test sets. Training contains 16 simulations at $0.5~\mathrm{mm}$ resolution (4,305 nodes). Tests contain 30 ID samples, 30 fine-mesh samples at $0.2~\mathrm{mm}$ resolution (58,176 nodes; Mesh OOD), and 16 samples with modified stimulus locations or parameters (Stimulus OOD). Metrics are voltage MSE over a $50~\mathrm{ms}$ free rollout and local activation time mean absolute error (LAT MAE) over nodes activated in both reference and prediction.
    \item \textbf{ISO17 molecular dynamics} \citep{schutt2017schnet}. ISO17 contains 19-atom organic molecules composed of hydrogen, carbon, and oxygen. Training uses eight conformations from each of 16 molecules (128 frames). Tests are partitioned by molecular identity into new conformations of seen training molecules (16,000 frames), molecules from the same \texttt{reference} source but excluded from training (85,000 frames; ``untrained reference molecules''), and 26 entirely unseen molecules from the independent \texttt{test-other} split (130,000 frames). Metrics are total-energy MAE and mean absolute error in atomic force components.
\end{enumerate}

Three controlled families complement the benchmarks. D1 contains single-mechanism, mixture, and missing-prior systems for sample efficiency, distractors, and neural completion. D2 uses completely known diffusion--reaction dynamics on ring, grid, and random geometric graphs to compare the full library with the minimal correct kernels. D3 combines gravity, springs, and damping to evaluate kernel mixtures and long rollouts under ID and OOD conditions. Appendix~\ref{app:controlled_details} gives generation and training details.

\textbf{Losses and protocol.} PDEBench and openCARP recursively predict a sequence of length $S$ and use multistep MSE:
\begin{equation}
    \mathcal{L}_{\mathrm{roll}}=\frac{1}{S}\sum_{s=1}^{S}\frac{1}{N d_h}\left\|\mathbf{W}\left(\widehat{\mathbf{H}}^{t+s}-\mathbf{H}^{t+s}\right)\right\|_F^2,
    \label{eq:rollout_loss}
\end{equation}
where $\mathbf W$ is a fixed channel-scale transform. PDEBench uses the original two-channel state ($\mathbf W=\mathbf I$), whereas openCARP uses $(V_m+85)/100$. Gate-entropy regularization is $\mathcal R_{\mathrm{gate}}$ with coefficient $\lambda_{\mathrm{gate}}$; all three main experiments use $\lambda_{\mathrm{gate}}=0$, and the optimizer implements weight decay. For ISO17, atomic numbers are embedded as $\mathbf h_i^{(0)}=\operatorname{Embedding}(Z_i)$. An atomic-energy readout produces $\widehat E=\sum_{i=1}^{N}\rho(\mathbf h_i^{(L)})+b_E$, and conservative forces follow from $\widehat{\mathbf F}_i=-\partial\widehat E/\partial\mathbf r_i$. Training uses
\begin{equation}
    \mathcal{L}_{\mathrm{mol}}=\frac{1}{B}\sum_{n=1}^{B}\left(\frac{\widehat E_n-E_n}{\sigma_E}\right)^2
    +\frac{1}{B}\sum_{n=1}^{B}\frac{1}{3N_n}\left\|\frac{\widehat{\mathbf F}_n-\mathbf F_n}{\sigma_F}\right\|_F^2
    +\lambda_{\mathrm{gate}}\mathcal R_{\mathrm{gate}},
    \label{eq:molecular_loss}
\end{equation}
where $\sigma_E$ is the training-set energy standard deviation and $\sigma_F$ is the training-set force RMS. Models within a task use the same split, history interface, supervision, and metrics. Main results report means and sample standard deviations over independent runs on fixed splits. Appendix~\ref{app:training_details} lists optimization, seeds, gate temperatures, and calibration ranges.

\subsection{Two-dimensional reaction--diffusion}
\label{sec:e1_results}

For PDEBench, the message library contains a discrete graph-diffusion kernel, a Gaussian distance-modulated diffusion kernel, and a message MLP. The update library contains a FitzHugh--Nagumo-type reaction kernel, a polynomial reaction kernel, and an update MLP. With 16 training trajectories, we compare TaskKernel-GNN with FNO, U-Net, GNO, MeshGraphNet, and MP-PDE \citep{pfaff2020learning,brandstetter2022message,li2020fourier,li2020neural,ronneberger2015u} over 50 autoregressive steps in ID, Temporal OOD, and Mesh OOD tests. Cross-model paired statistics use the 10 trajectories available for every method. TaskKernel-GNN is additionally evaluated on all 200 trajectories in each test scenario to characterize long-horizon numerical behavior.

\begin{table}[htbp]
\centering
\caption{PDEBench 50-step rollout on the 10 test trajectories shared by all models. Values are mean $\pm$ sample standard deviation over three independent seeds. Lower MSE is better; $R_{\mathrm{amp}}$ and $R_{\mathrm{grad}}$ are better when closer to one. Bold values are the best mean for each metric and scenario.}
\label{tab:pdebench_results}
\resizebox{\textwidth}{!}{%
\begin{tabular}{lccc}
\toprule
Model & MSE $\downarrow$ & $R_{\mathrm{amp}}$ ($\to1$) & $R_{\mathrm{grad}}$ ($\to1$) \\
\midrule
\multicolumn{4}{c}{\textbf{ID}} \\
\midrule
FNO & $0.002930 \pm 0.000096$ & $0.1558 \pm 0.0355$ & $0.1885 \pm 0.0555$ \\
U-Net & $0.003468 \pm 0.000747$ & $0.2328 \pm 0.1660$ & $0.2737 \pm 0.2222$ \\
GNO & $0.003228 \pm 0.000340$ & $0.2391 \pm 0.1088$ & $0.3049 \pm 0.1444$ \\
MeshGraphNet & $0.003061 \pm 0.000076$ & $0.0970 \pm 0.0573$ & $0.1308 \pm 0.0952$ \\
MP-PDE & $\mathbf{0.002920 \pm 0.000010}$ & $0.0439 \pm 0.0048$ & $0.0182 \pm 0.0048$ \\
TaskKernel-GNN & $0.006158 \pm 0.000047$ & $\mathbf{0.7665 \pm 0.0653}$ & $\mathbf{0.8882 \pm 0.0317}$ \\
\midrule
\multicolumn{4}{c}{\textbf{Temporal OOD}} \\
\midrule
FNO & $0.011027 \pm 0.000695$ & $0.0764 \pm 0.0175$ & $0.1007 \pm 0.0302$ \\
U-Net & $0.008191 \pm 0.004706$ & $0.2008 \pm 0.2167$ & $0.2566 \pm 0.3130$ \\
GNO & $\mathbf{0.001821 \pm 0.000882}$ & $\mathbf{0.5472 \pm 0.1585}$ & $0.6010 \pm 0.1854$ \\
MeshGraphNet & $0.004572 \pm 0.005889$ & $0.4874 \pm 0.4215$ & $0.5592 \pm 0.4892$ \\
MP-PDE & $0.010708 \pm 0.000311$ & $0.0213 \pm 0.0025$ & $0.0094 \pm 0.0024$ \\
TaskKernel-GNN & $0.004018 \pm 0.000496$ & $0.3846 \pm 0.0272$ & $\mathbf{0.7040 \pm 0.0290}$ \\
\midrule
\multicolumn{4}{c}{\textbf{Mesh OOD}} \\
\midrule
FNO & $\mathbf{0.002865 \pm 0.000107}$ & $0.1533 \pm 0.0341$ & $0.1974 \pm 0.0549$ \\
U-Net & $0.003497 \pm 0.000876$ & $0.2012 \pm 0.1555$ & $0.4619 \pm 0.4543$ \\
GNO & $0.003187 \pm 0.000336$ & $\mathbf{0.2323 \pm 0.1059}$ & $0.5937 \pm 0.2800$ \\
MeshGraphNet & $0.003051 \pm 0.000085$ & $0.0934 \pm 0.0554$ & $0.2473 \pm 0.1900$ \\
MP-PDE & $0.003091 \pm 0.000233$ & $0.0478 \pm 0.0009$ & $0.0755 \pm 0.0465$ \\
TaskKernel-GNN & $0.003617 \pm 0.000095$ & $0.2154 \pm 0.0149$ & $\mathbf{1.3780 \pm 0.2408}$ \\
\bottomrule
\end{tabular}%
}
\end{table}
\FloatBarrier

\begin{figure}[htbp]
\centering
\includegraphics[width=0.96\textwidth]{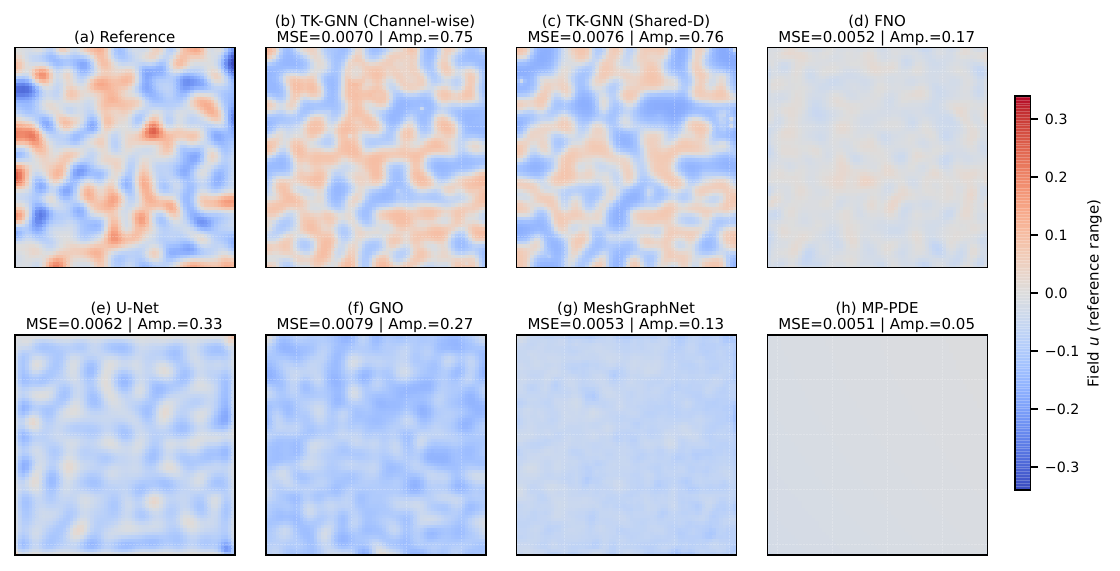}
\caption{Step-50 fields for PDEBench ID sample 0 with seed 0. Panels show (a) the reference; (b) TaskKernel-GNN with channel-wise diffusion parameters, corresponding to Table~\ref{tab:pdebench_results}; (c) TaskKernel-GNN with shared diffusion parameters; and (d)--(h) FNO, U-Net, GNO, MeshGraphNet, and MP-PDE. All panels use the reference range. MSE and amplitude ratio in panel titles describe this sample only.}
\label{fig:e1_qualitative}
\end{figure}
\FloatBarrier

Figure~\ref{fig:e1_qualitative} shows the step-50 field for one fixed ID sample. MP-PDE, MeshGraphNet, and FNO have final amplitude ratios of $0.05$, $0.13$, and $0.17$, respectively, and visibly lower spatial contrast than the reference. The channel-wise and shared-diffusion TaskKernel-GNN variants retain sharper pattern boundaries, with amplitude ratios of $0.75$ and $0.76$ and sample-wise MSEs of $0.0070$ and $0.0076$.

Table~\ref{tab:pdebench_results} reports cross-sample statistics on the 10 common trajectories. In the ID setting, MP-PDE and FNO have lower mean pointwise MSE than TaskKernel-GNN, whereas TaskKernel-GNN has amplitude and gradient-energy ratios of $0.7665\pm0.0653$ and $0.8882\pm0.0317$, closest to one among the compared methods. The respective reductions in deviation from one are $1-|1-0.7665|/|1-0.2391|=69.3\%$ relative to GNO for $R_{\mathrm{amp}}$, and $1-|1-0.8882|/|1-0.3049|=83.9\%$ relative to GNO for $R_{\mathrm{grad}}$. These are structural-metric deviations, not MSE reductions. In Temporal OOD, TaskKernel-GNN has $R_{\mathrm{grad}}=0.7040\pm0.0290$, whereas GNO has lower MSE and a higher amplitude ratio. On all 200 trajectories, the fractions of finite TaskKernel-GNN predictions are $(99.7\pm0.3)\%$ for ID and $(100.0\pm0.0)\%$ for Temporal OOD. In Mesh OOD, its mean amplitude ratio falls to $0.2078\pm0.0152$. With amplitude collapse defined as $R_{\mathrm{amp}}<0.2$, the collapse rate over all 200 fine-grid trajectories is $(33.5\pm40.4)\%$. Thus, for \textbf{RQ1}, TaskKernel-GNN retains step-50 amplitude and local gradients with 16 training trajectories, although MP-PDE and FNO achieve lower mean pointwise MSE. For \textbf{RQ2}, the seed-sensitive collapses identify a limitation in cross-resolution extrapolation. Numerical finiteness, pointwise error, and spatial-pattern retention quantify different aspects of long-horizon prediction.

\subsection{Cardiac electrophysiology}
\label{sec:e2_results}

For openCARP, the model uses eight historical transmembrane-voltage frames and context variables, including tissue conductivity and stimulus parameters, to autoregressively predict a $50~\mathrm{ms}$ free rollout. The TaskKernel-GNN message library contains an anisotropic finite-element diffusion kernel, a Gaussian distance-modulated finite-element kernel, and a continuous-coefficient MLP. The update library contains linear and polynomial reaction kernels and a history-conditioned MLP. The full model has 11,919 parameters. Analytical messages use a $P_1$ tetrahedral stiffness matrix and lumped mass approximation, with stability-constrained explicit substeps selected from a bound on diffusion-row weights within each output step. We compare TaskKernel-GNN with GNO (21,232 parameters), MeshGraphNet (34,320), and MP-PDE (45,744) in ID (4,305 nodes), Mesh OOD (58,176 nodes), and Stimulus OOD tests. Every baseline uses the same history interface, loss, split, and evaluation protocol.

\begin{table}[htbp]
\centering
\caption{Free $50~\mathrm{ms}$ rollouts on openCARP. Values are mean $\pm$ sample standard deviation over three seeds. Voltage MSE is in $\mathrm{mV}^2$ and LAT MAE is in $\mathrm{ms}$; both are lower when better. LAT MAE is computed only on nodes activated in both reference and prediction. Bold values are the best mean in each scenario.}
\label{tab:opencarp_results}
\resizebox{\textwidth}{!}{%
\begin{tabular}{lcccccc}
\toprule
 & \multicolumn{2}{c}{\textbf{ID}} & \multicolumn{2}{c}{\textbf{Mesh OOD}} & \multicolumn{2}{c}{\textbf{Stimulus OOD}} \\
\cmidrule(lr){2-3} \cmidrule(lr){4-5} \cmidrule(lr){6-7}
Model & MSE $\downarrow$ & LAT MAE $\downarrow$ & MSE $\downarrow$ & LAT MAE $\downarrow$ & MSE $\downarrow$ & LAT MAE $\downarrow$ \\
\midrule
GNO & $\mathbf{280.26 \pm 73.70}$ & $2.734 \pm 1.362$ & $4093.93 \pm 2787.37$ & $23.211 \pm 2.950$ & $373.27 \pm 232.98$ & $2.415 \pm 1.122$ \\
MeshGraphNet & $323.42 \pm 149.98$ & $2.213 \pm 0.729$ & $3556.80 \pm 218.01$ & $17.351 \pm 1.783$ & $\mathbf{319.22 \pm 97.44}$ & $\mathbf{2.234 \pm 0.933}$ \\
MP-PDE & $1328.85 \pm 1182.93$ & $11.112 \pm 11.551$ & $4370.83 \pm 704.71$ & $22.312 \pm 3.396$ & $1317.57 \pm 1090.50$ & $11.019 \pm 9.865$ \\
TaskKernel-GNN & $318.99 \pm 129.61$ & $\mathbf{1.790 \pm 0.386}$ & $\mathbf{571.90 \pm 227.55}$ & $\mathbf{2.585 \pm 0.911}$ & $702.69 \pm 268.73$ & $3.171 \pm 0.858$ \\
\bottomrule
\end{tabular}%
}
\end{table}

\begin{figure}[htbp]
\centering
\includegraphics[width=0.92\textwidth]{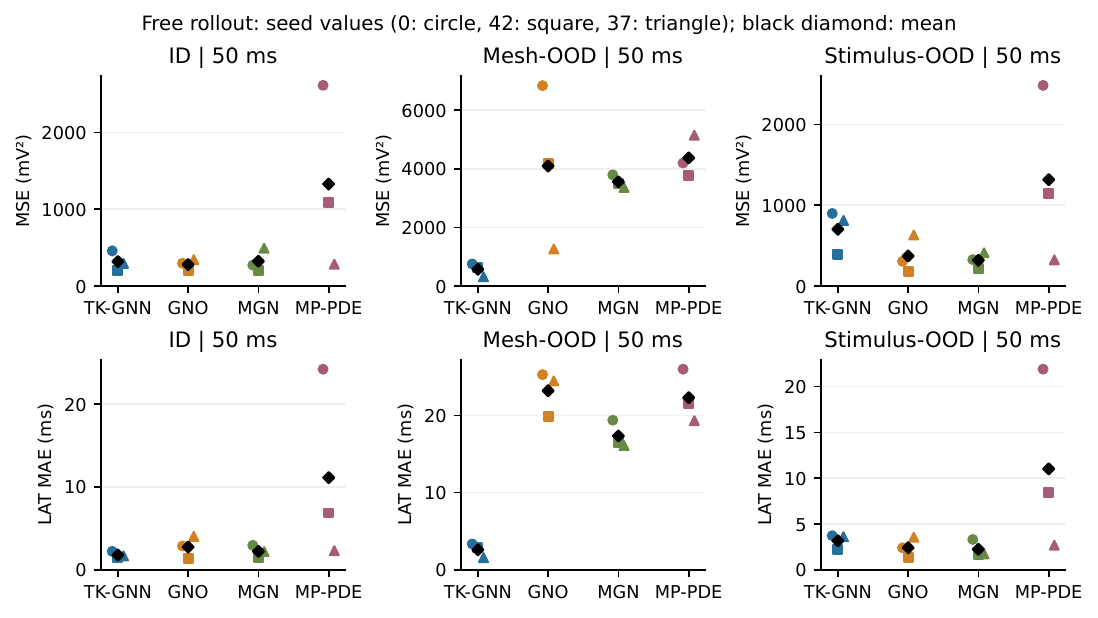}
\caption{Distributions of voltage MSE and LAT MAE in the three openCARP scenarios. Marker shapes denote seeds 0 (circle), 42 (square), and 37 (triangle); black diamonds show the three-run means. In Mesh OOD, TaskKernel-GNN has lower mean voltage MSE and LAT MAE than all three protocol-matched baselines.}
\label{fig:e2_quantitative}
\end{figure}
\FloatBarrier

In ID, TaskKernel-GNN obtains the lowest mean LAT MAE, $(1.790\pm0.386)~\mathrm{ms}$, while its voltage MSE, $(318.99\pm129.61)~\mathrm{mV}^2$, is below MeshGraphNet and MP-PDE and close to GNO. Its mean missed-activation rate is $(0.0065\pm0.0112)\%$. In the fine-grid test, where the node count increases by about $13.5\times$, baseline voltage MSE rises to $3556.80$--$4370.83~\mathrm{mV}^2$, mean missed activation is $84.08\%$--$90.48\%$, and LAT MAE exceeds $17~\mathrm{ms}$ even when restricted to jointly activated nodes. TaskKernel-GNN obtains $(571.90\pm227.55)~\mathrm{mV}^2$ and $(2.585\pm0.911)~\mathrm{ms}$ with zero mean missed and extra activation. Relative to the best baseline LAT MAE, MeshGraphNet at $17.351~\mathrm{ms}$, the mean reduction is $85.1\%$. In Stimulus OOD, MeshGraphNet and GNO have lower mean voltage MSE and LAT MAE than TaskKernel-GNN, whose LAT MAE is $(3.171\pm0.858)~\mathrm{ms}$. TaskKernel-GNN has zero mean missed activation, while its extra-activation rates are $6.45\%$ in ID and $7.51\%$ in Stimulus OOD. Corresponding slices appear in Figs.~\ref{fig:sup_e2_id} and \ref{fig:sup_e2_stimulus}.

\begin{figure}[htbp]
\centering
\includegraphics[width=0.96\textwidth]{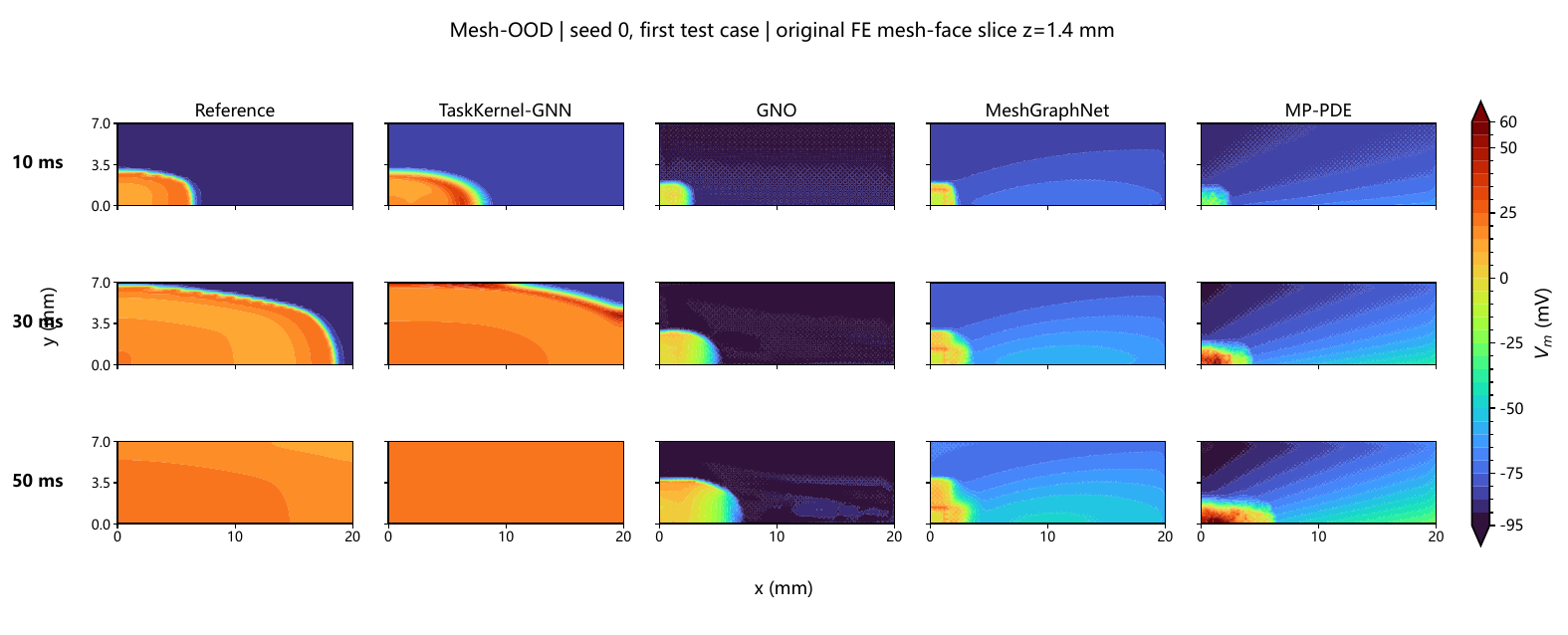}
\caption{Representative transmembrane-voltage slices for the first Mesh OOD test sample with seed 0 at $z=1.4~\mathrm{mm}$ and $10$, $30$, and $50~\mathrm{ms}$. TaskKernel-GNN retains outward depolarization-wave propagation on the fine mesh, whereas propagation by the protocol-matched baselines remains near the stimulus region.}
\label{fig:e2_mesh_visualization}
\end{figure}
\FloatBarrier

Figure~\ref{fig:e2_mesh_visualization} shows predictions after the spacing decreases from $0.5~\mathrm{mm}$ in training to $0.2~\mathrm{mm}$ in testing. From $10$ to $50~\mathrm{ms}$, the reference wavefront advances outward from the stimulus, while GNO, MeshGraphNet, and MP-PDE remain largely localized. This is consistent with their mean missed-activation rates above $84\%$. TaskKernel-GNN reproduces the outward wavefront, whose position remains close to the reference at all three displayed times.

With only 16 training simulations, TaskKernel-GNN completes a $50~\mathrm{ms}$ free rollout and attains the lowest mean ID LAT MAE, providing a limited-data long-horizon result for \textbf{RQ1}. For \textbf{RQ2}, the full model has lower mean voltage MSE and LAT MAE than all three baselines under mesh refinement, whereas MeshGraphNet and GNO have lower errors under stimulus changes. The experiment therefore indicates effective transfer across this resolution change but not uniformly superior transfer across forcing conditions.

\subsection{Molecular energy and atomic-force prediction}
\label{sec:e3_results}

For ISO17, training uses 128 frames: eight conformations from each of 16 molecules. The message stage combines chemical-bond, bond-angle, non-bonded interaction, pairwise MLP, three-body MLP, and continuous-filter kernels. Conservative forces are obtained from the negative spatial gradient of total energy, $\widehat{\mathbf F}_i=-\partial\widehat E/\partial\mathbf r_i$. TaskKernel-GNN has 23,210 parameters. We compare it with SchNet (64,897), PaiNN (94,273), and EGNN (56,692) \citep{schutt2017schnet,schutt2021equivariant,satorras2021n} on new conformations of seen molecules, untrained reference molecules, and entirely unseen molecules. Every baseline uses the same split, training conformations, joint energy--force objective, and full test coverage.

\begin{table}[htbp]
\centering
\caption{Molecular total-energy and atomic force-component MAE on the three ISO17 test splits. Energy is in $\mathrm{eV/molecule}$ and force in $\mathrm{eV}\,\text{\AA}^{-1}$. Values are mean $\pm$ sample standard deviation over three seeds. Bold values are the lowest mean in each split.}
\label{tab:iso17_results}
\resizebox{\textwidth}{!}{%
\begin{tabular}{lcccccc}
\toprule
 & \multicolumn{2}{c}{\textbf{New conformations of seen molecules}} & \multicolumn{2}{c}{\textbf{Untrained reference molecules}} & \multicolumn{2}{c}{\textbf{Entirely unseen molecules}} \\
\cmidrule(lr){2-3} \cmidrule(lr){4-5} \cmidrule(lr){6-7}
Model & Energy MAE $\downarrow$ & Force MAE $\downarrow$ & Energy MAE $\downarrow$ & Force MAE $\downarrow$ & Energy MAE $\downarrow$ & Force MAE $\downarrow$ \\
\midrule
SchNet & $0.1106 \pm 0.0088$ & $0.2803 \pm 0.0051$ & $0.3458 \pm 0.0236$ & $0.3615 \pm 0.0122$ & $0.3063 \pm 0.0224$ & $0.3696 \pm 0.0112$ \\
PaiNN & $\mathbf{0.0972 \pm 0.0026}$ & $\mathbf{0.2417 \pm 0.0084}$ & $0.3281 \pm 0.0113$ & $0.3408 \pm 0.0141$ & $0.3735 \pm 0.0187$ & $0.3552 \pm 0.0169$ \\
EGNN & $0.1941 \pm 0.0228$ & $0.4066 \pm 0.0092$ & $0.4771 \pm 0.0461$ & $0.4284 \pm 0.0122$ & $0.4150 \pm 0.0154$ & $0.4426 \pm 0.0184$ \\
TaskKernel-GNN & $0.1280 \pm 0.0088$ & $0.2865 \pm 0.0146$ & $\mathbf{0.2789 \pm 0.0181}$ & $\mathbf{0.3057 \pm 0.0112}$ & $\mathbf{0.3034 \pm 0.0166}$ & $\mathbf{0.3153 \pm 0.0089}$ \\
\bottomrule
\end{tabular}%
}
\end{table}

On new conformations of seen molecules, PaiNN has the lowest energy and force MAE. SchNet is also slightly below TaskKernel-GNN, while TaskKernel-GNN is below EGNN on both metrics. On untrained reference molecules, TaskKernel-GNN has the lowest mean energy and force MAE. On entirely unseen molecules, it has the lowest mean force MAE, $0.3153\pm0.0089~\mathrm{eV}\,\text{\AA}^{-1}$, and an energy MAE close to SchNet.

\begin{figure}[htbp]
\centering
\includegraphics[width=0.94\textwidth]{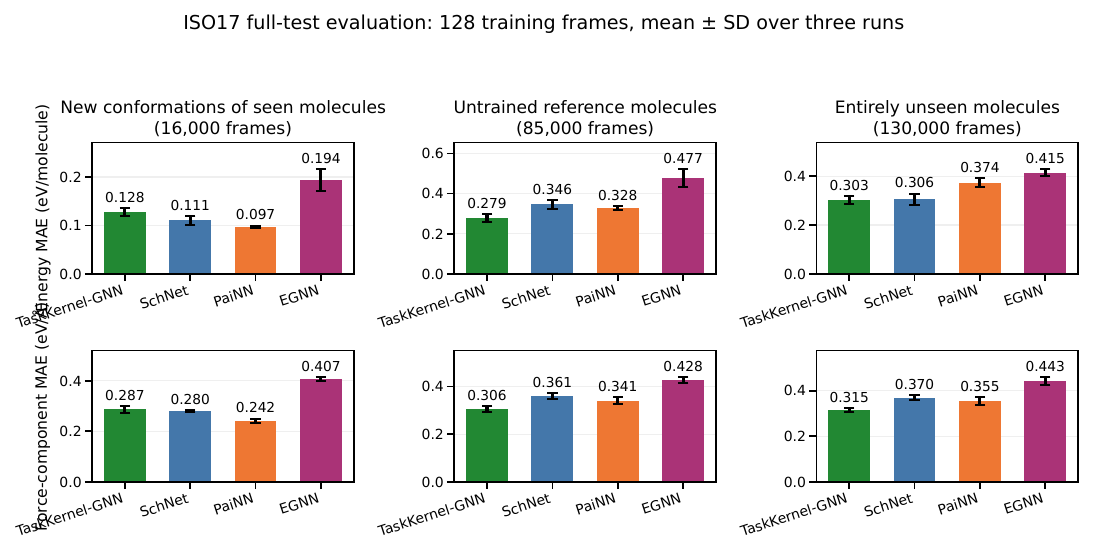}
\caption{Energy and atomic force-component MAE on the three complete ISO17 test splits after training on 128 frames. Bars and error bars are the means and standard deviations of three independent runs. TaskKernel-GNN has the lowest mean energy and force errors on untrained reference molecules and the lowest mean force error on entirely unseen molecules.}
\label{fig:e3_full_comparison}
\end{figure}

Figure~\ref{fig:e3_full_comparison} summarizes these changes. On entirely unseen molecules, TaskKernel-GNN reduces mean force-component MAE by $11.3\%$ relative to PaiNN. Absolute unseen-molecule error and the increase from seen to unseen molecules are different quantities: the TaskKernel-GNN force MAE increases by $10.0\%$ (from $0.2865$ to $0.3153~\mathrm{eV}\,\text{\AA}^{-1}$), which is above EGNN's approximately $8.9\%$ but below SchNet's $31.9\%$ and PaiNN's $47.0\%$. Thus, for the molecular-identity component of \textbf{RQ2}, TaskKernel-GNN achieves the lowest mean absolute force error on entirely unseen molecules. Parameter counts, a fixed-geometry force comparison, and molecular rollouts for three seeds are shown in Figs.~\ref{fig:sup_iso_params}, \ref{fig:sup_iso_force}, and \ref{fig:sup_iso_rollout}, respectively.

\subsection{Ablation studies}
\label{sec:ablation}

We examine five settings: the ISO17 kernel-family composition, D1 sample efficiency and distractors, D1 missing priors, D2 complete priors, and D3 mixed many-body interactions.

On a fixed ISO17 subset (1,024 seen-molecule frames, 5,440 untrained-reference frames, and 1,664 entirely unseen frames), we compare Chemical (A), which uses explicit chemical-structure kernels only (20,073 parameters); Continuous (B), which uses continuous-filter kernels only (15,941); and Combined (C), which retains both families (23,210). The configurations have different trainable parameter counts, so Table~\ref{tab:iso17_ablation} compares their overall predictive performance.

\begin{table}[!htbp]
\centering
\caption{ISO17 kernel-family ablation on fixed test subsets. Chemical (A) removes continuous filters; Continuous (B) removes explicit chemical-structure kernels; Combined (C) retains both. Values are mean $\pm$ sample standard deviation over three seeds. Energy and force units are $\mathrm{eV/molecule}$ and $\mathrm{eV}\,\text{\AA}^{-1}$. Bold values are the lowest mean in each subset.}
\label{tab:iso17_ablation}
\resizebox{\textwidth}{!}{%
\begin{tabular}{lcccccc}
\toprule
 & \multicolumn{2}{c}{\textbf{Seen molecules (1,024)}} & \multicolumn{2}{c}{\textbf{Untrained reference (5,440)}} & \multicolumn{2}{c}{\textbf{Entirely unseen (1,664)}} \\
\cmidrule(lr){2-3} \cmidrule(lr){4-5} \cmidrule(lr){6-7}
Configuration & Energy MAE $\downarrow$ & Force MAE $\downarrow$ & Energy MAE $\downarrow$ & Force MAE $\downarrow$ & Energy MAE $\downarrow$ & Force MAE $\downarrow$ \\
\midrule
Chemical (A) & $0.148 \pm 0.006$ & $0.345 \pm 0.004$ & $0.314 \pm 0.024$ & $0.366 \pm 0.006$ & $0.351 \pm 0.020$ & $0.364 \pm 0.001$ \\
Continuous (B) & $0.159 \pm 0.011$ & $0.335 \pm 0.006$ & $0.423 \pm 0.018$ & $0.373 \pm 0.008$ & $0.316 \pm 0.015$ & $0.382 \pm 0.004$ \\
Combined (C) & $\mathbf{0.122 \pm 0.008}$ & $\mathbf{0.286 \pm 0.015}$ & $\mathbf{0.280 \pm 0.018}$ & $\mathbf{0.304 \pm 0.011}$ & $\mathbf{0.303 \pm 0.018}$ & $\mathbf{0.316 \pm 0.009}$ \\
\bottomrule
\end{tabular}%
}
\end{table}
\FloatBarrier

Combined (C) has lower mean energy and force MAE than both single-family variants on all three fixed subsets. On entirely unseen molecules, force MAE is $0.364\pm0.001$ for Chemical (A), $0.382\pm0.004$ for Continuous (B), and $0.316\pm0.009~\mathrm{eV}\,\text{\AA}^{-1}$ for Combined (C). Based on the means, the combined configuration reduces error by $13.2\%$ and $17.3\%$ relative to Chemical and Continuous, respectively. This provides auxiliary evidence for combining kernel families; D1 directly tests missing candidates and distractors.

In the D1 Single system, generated by one Gaussian diffusion kernel and a cubic reaction kernel, we remove every analytical kernel to form an MLP-only baseline and compare it with TaskKernel-GNN using 1, 4, 16, or 64 training trajectories. In the Mixture system, generated by three true message and three true update kernels, we compare a minimal complete configuration (Minimal), the same library plus two irrelevant analytical distractors (Distractor), and MLP-only.

\begin{table}[!htbp]
\centering
\caption{D1 80-step rollout NRMSE (mean $\pm$ sample standard deviation over five seeds). Minimal retains the true analytical candidates and low-initial-weight MLPs; Distractor adds two analytical distractors; MLP-only removes all analytical candidates. The constructed oracle has zero error and is excluded from model ranking. Bold values are the lowest error for each system and budget.}
\label{tab:d1_sample_mixture}
\resizebox{\textwidth}{!}{%
\begin{tabular}{llcccc}
\toprule
System & Configuration & 1 trajectory & 4 trajectories & 16 trajectories & 64 trajectories \\
\midrule
\multirow{2}{*}{Single} & TaskKernel-GNN & $\mathbf{0.06951 \pm 0.00423}$ & $\mathbf{0.04493 \pm 0.00167}$ & $\mathbf{0.03947 \pm 0.00092}$ & $\mathbf{0.03874 \pm 0.00161}$ \\
 & MLP-only & $0.09819 \pm 0.00880$ & $0.06897 \pm 0.00333$ & $0.06758 \pm 0.00123$ & $0.06823 \pm 0.00061$ \\
\midrule
\multirow{3}{*}{Mixture} & Minimal & $\mathbf{0.03403 \pm 0.00387}$ & $\mathbf{0.00234 \pm 0.00018}$ & $\mathbf{0.00242 \pm 0.00011}$ & $\mathbf{0.00266 \pm 0.00009}$ \\
 & Distractor & $0.05047 \pm 0.00237$ & $0.01341 \pm 0.00050$ & $0.01609 \pm 0.00032$ & $0.01483 \pm 0.00021$ \\
 & MLP-only & $0.14130 \pm 0.09061$ & $0.05468 \pm 0.00128$ & $0.05252 \pm 0.00096$ & $0.05108 \pm 0.00113$ \\
\bottomrule
\end{tabular}%
}
\end{table}
\FloatBarrier

Across all 20 Single runs (four budgets and five seeds), TaskKernel-GNN assigns the largest gate weight to the generating kernel. With 1 and 64 training trajectories, its NRMSE is $0.06951$ and $0.03874$, respectively, reductions of $29.2\%$ and $43.2\%$ from MLP-only. For \textbf{RQ1}, the matching task kernels therefore correspond to lower long-horizon error over the tested limited-data budgets. In Mixture with four trajectories, Minimal, Distractor, and MLP-only have NRMSE of $0.00234$, $0.01341$, and $0.05468$. Distractors increase error relative to Minimal but remain below MLP-only. Appendix Fig.~\ref{fig:sup_d1_mixture} shows the complete curves and gate-identification errors. Distractor message kernels retain approximately $27.1\%$--$28.6\%$ gate weight across the four budgets. For the distractor component of \textbf{RQ3}, the gates combine useful candidates well enough for Distractor to outperform MLP-only, but they do not suppress distractors to zero and do not match Minimal.

We next remove the dominant analytical message kernel, the dominant update kernel, or both, creating three incomplete candidate libraries. For each condition, an MLP completion branch (with MLP) is compared with the same incomplete library without MLP over 1, 4, 16, and 64 training trajectories.

\begin{table}[!htbp]
\centering
\caption{D1 80-step rollout NRMSE with missing analytical mechanisms. Each condition is evaluated over five paired seeds. Paired mean improvement is $100\%\times(1-\mathrm{NRMSE}_{\mathrm{with}}/\mathrm{NRMSE}_{\mathrm{without}})$; negative values mean that adding the MLP increases error. Bold values are lower within a missing-mechanism condition and budget.}
\label{tab:d1_missing}
\resizebox{\textwidth}{!}{%
\begin{tabular}{lcccc}
\toprule
Missing mechanism & Training trajectories & Without MLP & With MLP & Paired improvement \\
\midrule
\multirow{4}{*}{Message kernel} & 1 & $\mathbf{0.05118}$ & $0.07193$ & $-40.37\%$ \\
 & 4 & $0.05053$ & $\mathbf{0.03434}$ & $32.03\%$ \\
 & 16 & $0.05279$ & $\mathbf{0.03144}$ & $40.44\%$ \\
 & 64 & $0.05224$ & $\mathbf{0.03090}$ & $40.85\%$ \\
\midrule
\multirow{4}{*}{Update kernel} & 1 & $\mathbf{0.13893}$ & $0.25238$ & $-81.66\%$ \\
 & 4 & $0.12894$ & $\mathbf{0.07649}$ & $40.68\%$ \\
 & 16 & $0.13105$ & $\mathbf{0.08539}$ & $34.84\%$ \\
 & 64 & $0.12938$ & $\mathbf{0.07749}$ & $40.11\%$ \\
\midrule
\multirow{4}{*}{Both kernels} & 1 & $\mathbf{0.15630}$ & $0.29534$ & $-89.01\%$ \\
 & 4 & $0.14307$ & $\mathbf{0.09806}$ & $31.46\%$ \\
 & 16 & $0.14909$ & $\mathbf{0.07825}$ & $47.51\%$ \\
 & 64 & $0.14395$ & $\mathbf{0.07905}$ & $45.09\%$ \\
\bottomrule
\end{tabular}%
}
\end{table}
\FloatBarrier

With 4, 16, or 64 trajectories, the MLP configuration has lower NRMSE than its no-MLP counterpart for all five paired seeds in all three missing-mechanism conditions. At 16 trajectories, message-missing, update-missing, and double-missing NRMSE falls from $0.05279$ to $0.03144$ ($40.44\%$), $0.13105$ to $0.08539$ ($34.84\%$), and $0.14909$ to $0.07825$ ($47.51\%$), respectively. With one trajectory, adding the MLP instead increases error by $40.37\%$, $81.66\%$, and $89.01\%$.

\begin{figure}[!htbp]
\centering
\includegraphics[width=0.98\textwidth]{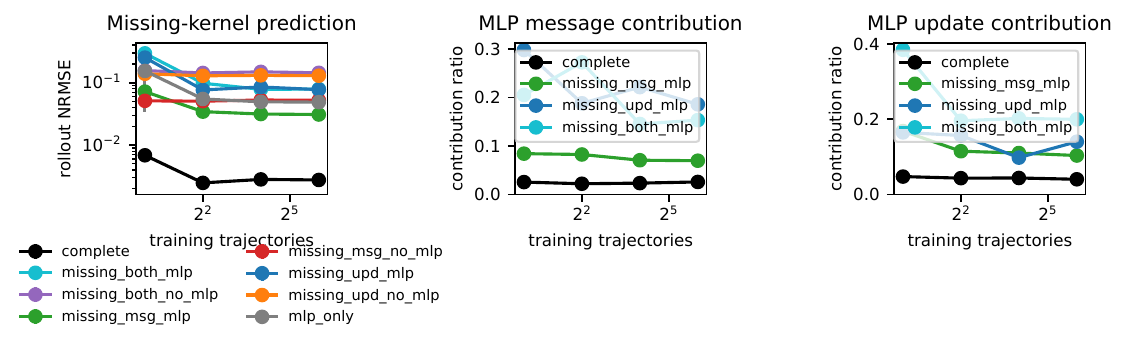}
\caption{Neural-kernel completion when D1 analytical candidates are missing. Left: 80-step NRMSE for 1, 4, 16, and 64 training trajectories. Center and right: numerical contribution ratios of the message and update MLPs during rollout.}
\label{fig:d1_missing}
\end{figure}
\FloatBarrier

Figure~\ref{fig:d1_missing} separates neural branches' numerical contributions from their gate weights. With 64 trajectories, message/update MLP contribution ratios are $0.02592/0.04052$ for the complete library, $0.06965/0.10361$ when the message kernel is missing, $0.18578/0.14031$ when the update kernel is missing, and $0.15325/0.19982$ when both are missing. Gate weights measure mixture proportions; these contribution ratios measure numerical participation in the output. For the missing-prior component of \textbf{RQ3}, MLP completion lowers rollout error at the tested budgets of 4, 16, and 64 trajectories and its contribution increases with missing priors, whereas all three errors rise with one trajectory. Even with MLP completion, incomplete libraries remain worse than the complete library, and update-missing or double-missing variants remain worse than MLP-only.

In D2, where the graph reaction--diffusion mechanism is completely known, we ablate the full model (B8-TaskKernel, 258 parameters) by removing MLP branches and redundant analytical candidates until only the correct single message and update kernels remain (B2L-LearnedSingle, 3 parameters). We also compare an approximate physics model with a neural residual (B7-PhysicsResidual, 242 parameters).

\begin{table}[!htbp]
\centering
\caption{D2 200-step rollout NRMSE with complete physical priors, averaged over evaluated graph topologies and three seeds. B2L retains only the correct learnable message and update kernels; B3 and B4 retain multiple candidates in one stage; B5 removes MLPs from the full analytical library; B7 is approximate physics plus a neural residual; and B8 is the full model. Bold values are the lowest errors.}
\label{tab:d2_ablation_results}
\resizebox{\textwidth}{!}{%
\begin{tabular}{lccccc}
\toprule
Configuration & Parameters & 1 trajectory & 4 trajectories & 16 trajectories & 64 trajectories \\
\midrule
B2L-LearnedSingle & 3 & $\mathbf{0.00479}$ & $\mathbf{0.00182}$ & $\mathbf{0.00332}$ & $\mathbf{0.00446}$ \\
B3-MultiMsg & 8 & $0.00944$ & $0.00678$ & $0.00750$ & $0.00847$ \\
B4-MultiUpd & 9 & $0.09929$ & $0.07027$ & $0.07156$ & $0.07772$ \\
B5-NoMLP & 14 & $0.10503$ & $0.07062$ & $0.07098$ & $0.07729$ \\
B7-PhysicsResidual & 242 & $0.10395$ & $0.06488$ & $0.05799$ & $0.06318$ \\
B8-TaskKernel & 258 & $0.07660$ & $0.04572$ & $0.06514$ & $0.06808$ \\
\bottomrule
\end{tabular}%
}
\end{table}
\FloatBarrier

B2L-LearnedSingle has the lowest 200-step error at every budget. With four trajectories its NRMSE is $0.00182$, compared with $0.00678$ for B3-MultiMsg and $0.04572$--$0.07062$ for B4-MultiUpd, B5-NoMLP, and B8-TaskKernel. B8 is worse than B2L at every budget but better than B5, which uses the same analytical library without the MLP. Thus, the comparison supports a minimal correct model over a full redundant library, but it does not imply that the neural branch itself is unhelpful.

\begin{figure}[!htbp]
\centering
\includegraphics[width=0.96\textwidth]{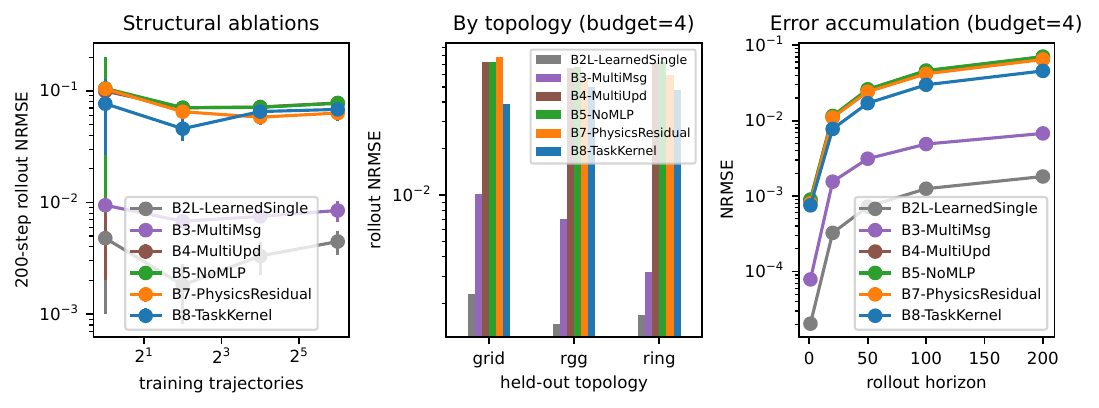}
\caption{D2 structural ablations with complete priors. Left: 200-step NRMSE versus the number of training trajectories. Center: topology-specific performance on grid, random geometric (rgg), and ring graphs with four trajectories. Right: error accumulation over 200 steps with four trajectories.}
\label{fig:d2_ablation}
\end{figure}
\FloatBarrier

Figure~\ref{fig:d2_ablation} shows that B2L has the lowest error on grid, rgg, and ring topologies and its error curve remains below configurations with redundant candidates throughout the 200-step rollout. For \textbf{RQ4}, when the correct single message and update kernels are completely specified, B2L has lower error than the full B8 model across the four tested budgets and three topologies. B8's advantage over B5 further shows that retaining a neural branch can reduce error for the same redundant candidate set.

In the D3 mixed many-body system with gravity, spring restoration, and damping, we compare the full TaskKernel-GNN, the best single analytical kernel (Learned-Single), MLP-only, complete known physics plus a residual (Physics+Residual), and an implementation-check upper bound containing only the three true force kernels (Learned-True-Set).

\begin{table}[!htbp]
\centering
\caption{D3 position-rollout NRMSE (mean over three seeds). Learned-True-Set uses the three true analytical force kernels and the correct integrator as an implementation check. Bold values are the lowest mean outside this check.}
\label{tab:d3_ablation_results}
\resizebox{\textwidth}{!}{%
\begin{tabular}{lccccc}
\toprule
Test condition & Learned-True-Set & Learned-Single & MLP-only & Physics+Residual & TaskKernel-GNN \\
\midrule
ID & $0.000000$ & $0.016070$ & $0.003418$ & $\mathbf{0.000154}$ & $0.001360$ \\
SizeOOD-N12 & $0.000001$ & $0.020436$ & $0.005556$ & $\mathbf{0.000342}$ & $0.002349$ \\
SizeOOD-N20 & $0.000000$ & $0.014715$ & $0.019714$ & $\mathbf{0.001454}$ & $0.010864$ \\
ParameterOOD & $0.000001$ & $0.023390$ & $0.008926$ & $\mathbf{0.000448}$ & $0.002880$ \\
TopologyOOD-chain & $0.000001$ & $0.020693$ & $0.005459$ & $\mathbf{0.000183}$ & $0.002679$ \\
TopologyOOD-ring & $0.000001$ & $0.040545$ & $0.021205$ & $\mathbf{0.000433}$ & $0.002949$ \\
TopologyOOD-branched & $0.000001$ & $0.024416$ & $0.011418$ & $\mathbf{0.000225}$ & $0.002780$ \\
SE2-OOD & $0.000000$ & $0.009503$ & $0.002335$ & $\mathbf{0.000118}$ & $0.000709$ \\
InitialStateOOD & $0.000001$ & $0.024743$ & $0.009132$ & $\mathbf{0.000376}$ & $0.001947$ \\
LongRolloutOOD & $0.000001$ & $0.056268$ & $0.014149$ & $\mathbf{0.000707}$ & $0.006076$ \\
\bottomrule
\end{tabular}%
}
\end{table}
\FloatBarrier

TaskKernel-GNN has lower position NRMSE than Learned-Single and MLP-only in all 10 ID/OOD conditions. In ID, the three errors are $0.001360$, $0.016070$, and $0.003418$. Under SizeOOD-N12 and SizeOOD-N20, TaskKernel-GNN has position NRMSE of $0.002349$ and $0.010864$, below Learned-Single and MLP-only but above Physics+Residual. These two size-transfer results provide supplementary evidence for the system-size component of \textbf{RQ2}. Physics+Residual has lower position NRMSE than TaskKernel-GNN in all 10 conditions.

\begin{figure}[!ht]
\centering
\includegraphics[width=0.82\textwidth]{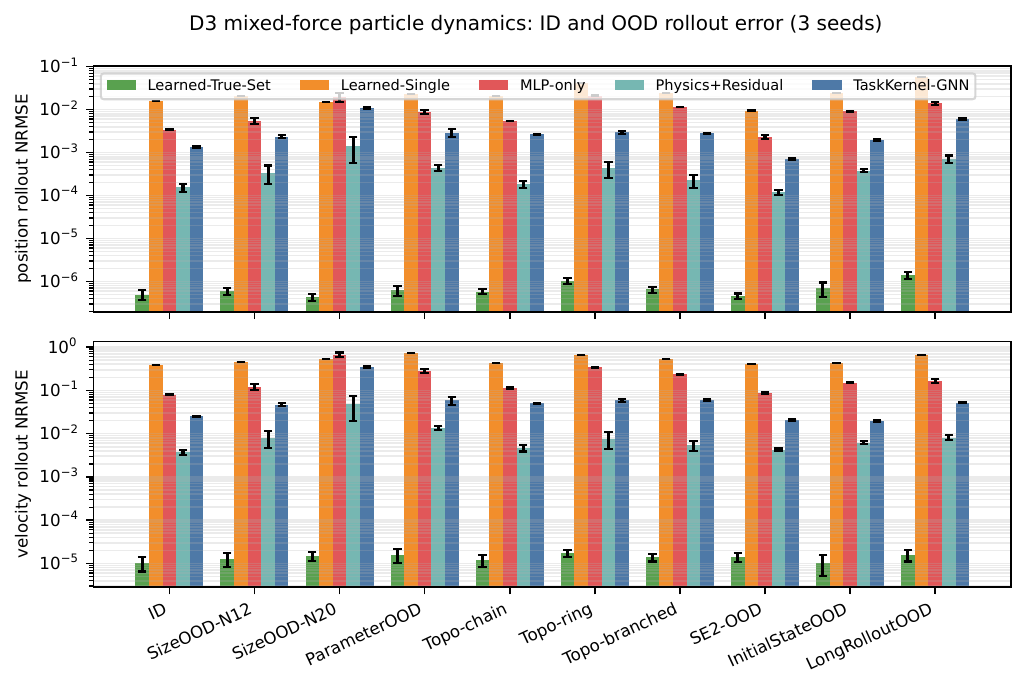}
\caption{D3 position (top) and velocity (bottom) rollout NRMSE in ID and nine OOD conditions. The three-seed position means in Table~\ref{tab:d3_ablation_results} show that TaskKernel-GNN is below MLP-only and Learned-Single in all 10 conditions; the lower panel displays corresponding velocity-error trends.}
\label{fig:d3_rollout}
\end{figure}
\FloatBarrier

Figure~\ref{fig:d3_rollout} shows position and velocity trends; Table~\ref{tab:d3_ablation_results} provides the position means. Appendix Fig.~\ref{fig:sup_d3_gates} shows that the true gravity, spring, and damping message kernels receive approximately $66.0\%$ total gate weight, the semi-implicit integrator receives $98.98\%$ update weight, and the Gaussian distractor plus message MLP receive approximately $34.0\%$ message weight. These are soft mixture proportions, not sparse identification of a governing equation. Together, D2 and D3 answer \textbf{RQ4}: when the true mechanisms are known, compact models built around those mechanisms can have lower rollout error than the complete multi-kernel configuration. In D2, the correct single message and update kernels have the lowest mean 200-step error at all four budgets. In D3, complete physical forces plus a neural residual have lower position NRMSE than the full TaskKernel-GNN in all 10 conditions.

\FloatBarrier

\section{Conclusion}
\label{sec:conclusion}

We introduced TaskKernel-GNN, which combines parameterized structured task kernels and neural completion in a message generation--neighborhood aggregation--node update architecture. Calibration using fixed reference RMS scales and independent temperature-controlled gates enables known local mechanisms and data-driven compensation to be learned together when priors are useful but incomplete. Controlled experiments show lower error for analytical kernels matching the generator at budgets of 1, 4, 16, and 64 trajectories. With incomplete candidate libraries, neural completion lowers rollout error at 4, 16, and 64 trajectories but increases test error with one trajectory. On scientific benchmarks, TaskKernel-GNN retains reaction--diffusion amplitude and gradients in ID rollouts, produces low LAT error under fine-mesh cardiac transfer, and attains the lowest mean force MAE on entirely unseen ISO17 molecules. It does not outperform specialized baselines on every ID task, remains seed-sensitive in fine-mesh PDEBench rollouts, and can be outperformed by a minimal correct physics model when the mechanism is completely known. Its intended operating regime is therefore grey-box dynamics in which candidate priors provide useful local structure but do not completely describe system evolution. Future work will consider state-conditioned local gates, cross-resolution rollout constraints, sparse control of redundant candidates, automated task-kernel construction, and more complex dynamic and multiscale graphs.

\clearpage
\appendix

\section{Experimental configuration details}
\label{app:training_details}

\subsection{Main-task training configurations}

\paragraph{PDEBench.}
TaskKernel-GNN uses Adam with learning rate $10^{-3}$, weight decay $10^{-6}$, gradient-norm clipping at 2, a 10-step training window, and at most 20,000 updates. Independent seeds are 0, 1, and 2. Message and update gate temperatures are fixed at 0.1 and gate-entropy regularization is zero. RMS multipliers for analytical message and update candidates are determined from training data and frozen during optimization.

\paragraph{openCARP.}
The model uses AdamW with learning rate $10^{-3}$, weight decay $10^{-6}$, a 10-step training window, and at most 20,000 updates. Independent seeds are 0, 42, and 37. Message and update temperatures are 0.1 and gate-entropy regularization is zero. RMS calibration is applied only to analytical message candidates; update candidates are not additionally scaled. Stability-constrained explicit internal substeps are taken within each $1~\mathrm{ms}$ output interval according to the diffusion-row-weight bound.

\paragraph{ISO17.}
All three TaskKernel compositions use Adam with learning rate $10^{-3}$, weight decay $10^{-6}$, batch size 16, and 6,000 updates. Independent seeds are 0, 42, and 37. Message and update temperatures anneal from 1.0 to 0.5 after remaining at the initial value for the first 30\% of training. Entropy regularization is zero and all calibration multipliers are one. Model selection uses normalized joint energy--force MSE on a fixed validation set; test data are excluded.

\subsection{Controlled and ablation configurations}
\label{app:controlled_details}

\paragraph{D1 single mechanism, mixture, and missing priors.}
All three studies use 24-node graphs, 80-step trajectories, a pool of 64 training trajectories, 32 validation trajectories, and 64 test trajectories. Budgets contain 1, 4, 16, or 64 training trajectories and each condition uses five seeds. Single and Mixture use Adam with cosine scheduling for 900 updates; Missing-prior uses 1,200 updates. Checkpoints are selected using fixed validation metrics.

\paragraph{D2 controlled system with complete priors.}
Tests cover ring, grid, and random geometric graphs; training/test node counts are 32/64; the training window is 20 steps; and free rollout is 200 steps. Budgets contain 1, 4, 16, or 64 trajectories with three seeds. Table~\ref{tab:d2_ablation_results} reports 200-step NRMSE aggregated over evaluated graph datasets. Per-topology results check whether the overall trend is driven by one topology.

\paragraph{D3 mixed many-body interactions.}
The study uses 12 training and four validation trajectories, three optimization seeds, time step $0.01$, RMS-calibration stabilizer $\varepsilon=0.1$, and initial neural-branch amplitude $\eta=0.1$. Every model receives the same masses, connectivity attributes, and task-level force parameters and uses ADD aggregation. Tests comprise ID and nine OOD conditions.

\section{Supplementary visual results}
\label{app:supplementary_figures}

\begin{figure}[htbp]
\centering
\includegraphics[width=\textwidth]{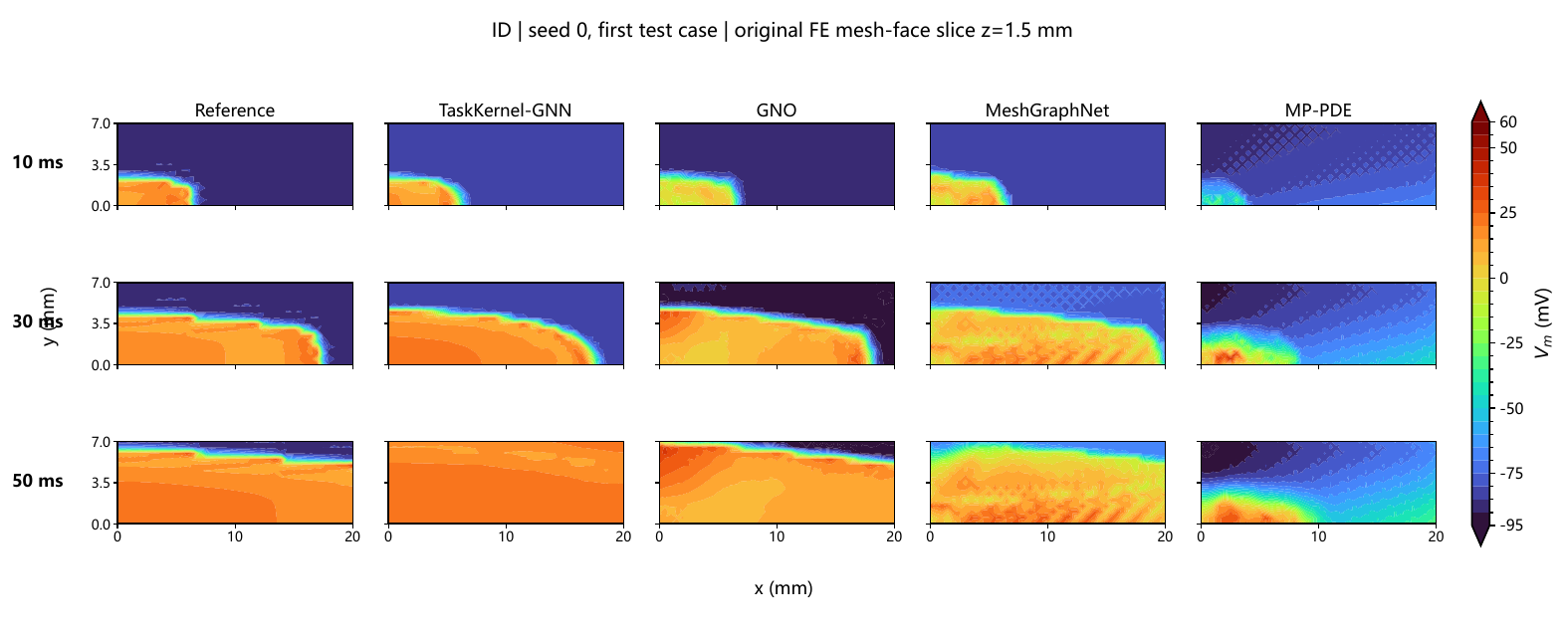}
\caption{Transmembrane-voltage slices at $z=1.5~\mathrm{mm}$ in the openCARP ID test. Columns are reference, TaskKernel-GNN, GNO, MeshGraphNet, and MP-PDE; rows are $10$, $30$, and $50~\mathrm{ms}$. The first seed-0 test sample is shown with a common color scale. Discrete finite-element faces are retained without visual smoothing; Table~\ref{tab:opencarp_results} gives quantitative metrics.}
\label{fig:sup_e2_id}
\end{figure}

\begin{figure}[htbp]
\centering
\includegraphics[width=\textwidth]{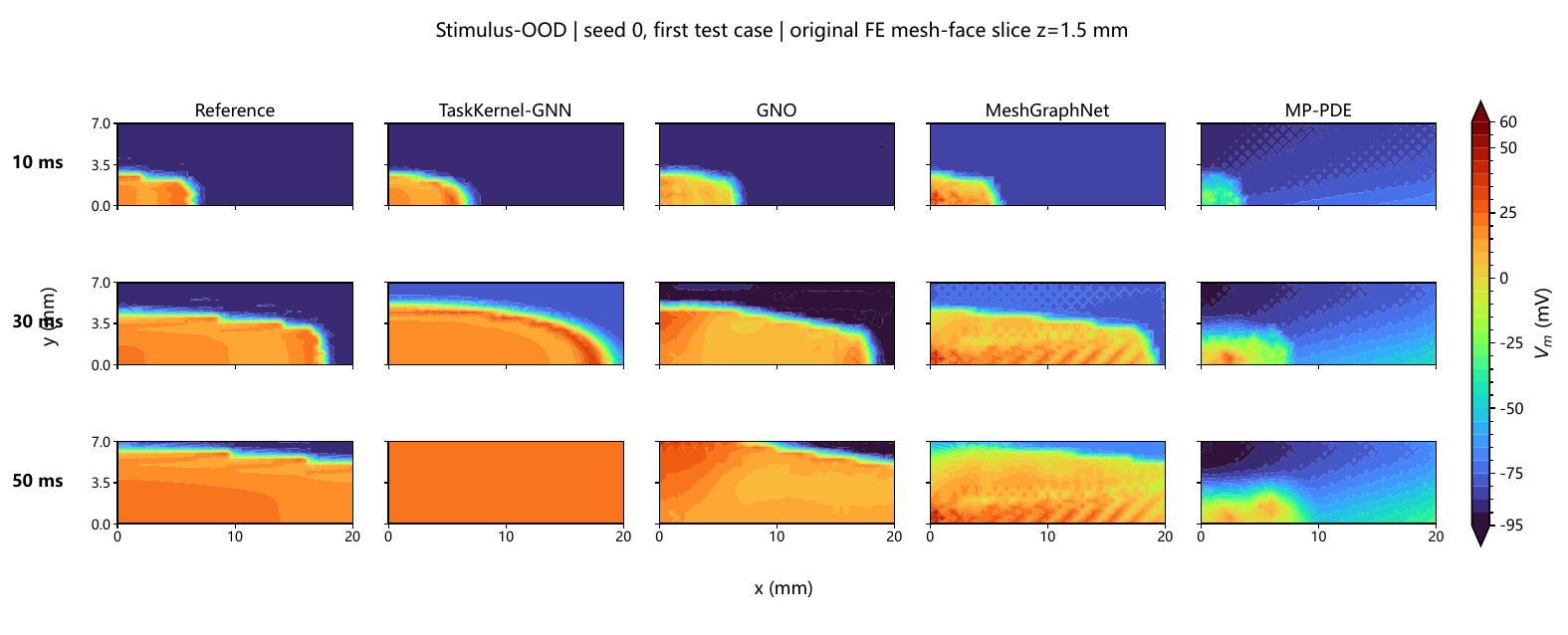}
\caption{Transmembrane-voltage slices at $z=1.5~\mathrm{mm}$ in the openCARP Stimulus OOD test. Model order, times, and color scale match Fig.~\ref{fig:sup_e2_id}. TaskKernel-GNN propagates the wavefront, but extra activation remains visible at $50~\mathrm{ms}$, consistent with the reported extra-activation rate.}
\label{fig:sup_e2_stimulus}
\end{figure}

\begin{figure}[htbp]
\centering
\includegraphics[width=0.95\textwidth]{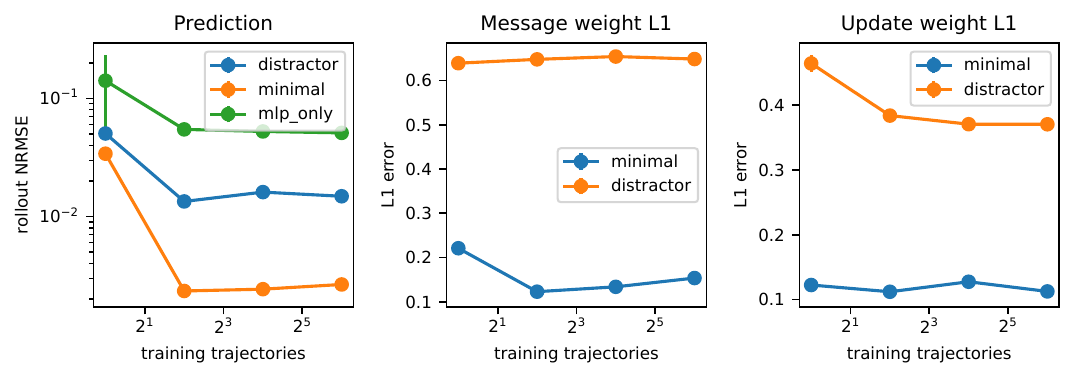}
\caption{Supplementary D1 Mixture results: 80-step rollout error and gate-weight identification errors in message and update stages. Minimal includes true analytical candidates and low-initial-weight MLPs; Distractor adds irrelevant candidates; MLP-only contains no analytical candidates.}
\label{fig:sup_d1_mixture}
\end{figure}

\begin{figure}[htbp]
\centering
\includegraphics[width=0.92\textwidth]{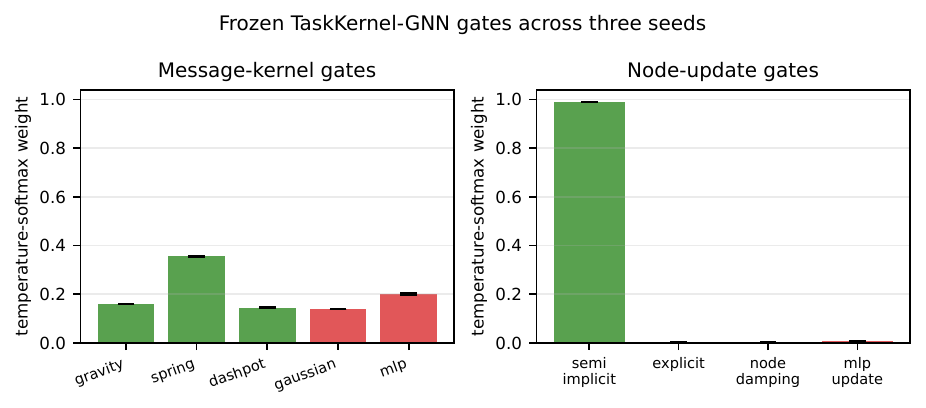}
\caption{Gate allocation of the full TaskKernel-GNN in D3. True gravity, spring, and damping message kernels receive about $66.0\%$ total weight; the Gaussian distractor and message MLP receive about $34.0\%$; and the semi-implicit integrator receives about $98.98\%$ of the update weight. The gates form a soft mixture rather than a strictly sparse selection.}
\label{fig:sup_d3_gates}
\end{figure}

\begin{figure}[htbp]
\centering
\includegraphics[width=0.78\textwidth]{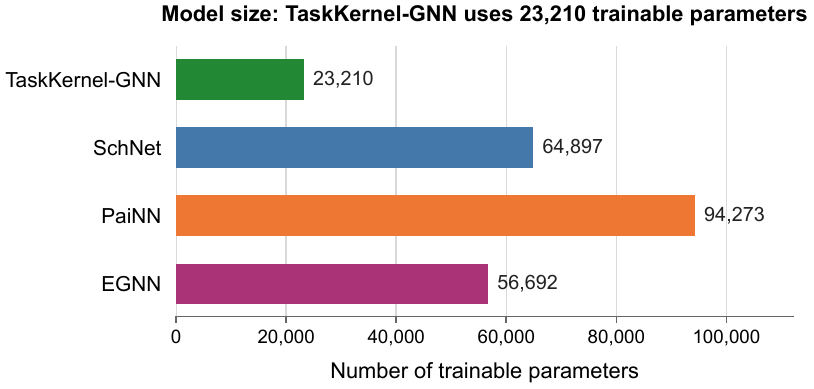}
\caption{Trainable parameter counts of the ISO17 comparison models.}
\label{fig:sup_iso_params}
\end{figure}

\begin{figure}[htbp]
\centering
\includegraphics[width=0.92\textwidth]{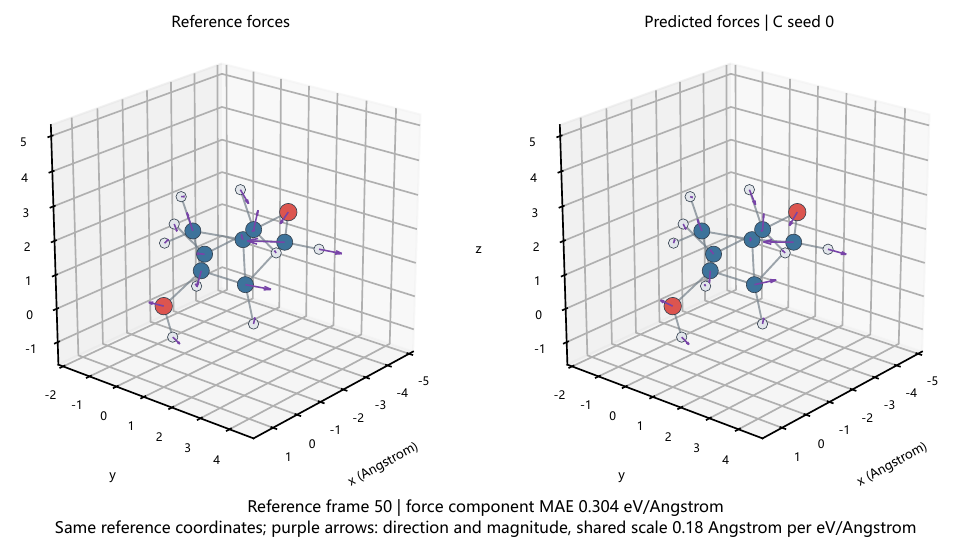}
\caption{Reference and TaskKernel-GNN atomic forces for a fixed ISO17 geometry (seed 0, frame 50). The panels use the same geometry, view, and arrow scale. This single-sample visualization is qualitative; Fig.~\ref{fig:e3_full_comparison} reports full-test statistics.}
\label{fig:sup_iso_force}
\end{figure}

\begin{figure}[htbp]
\centering
\includegraphics[width=\textwidth]{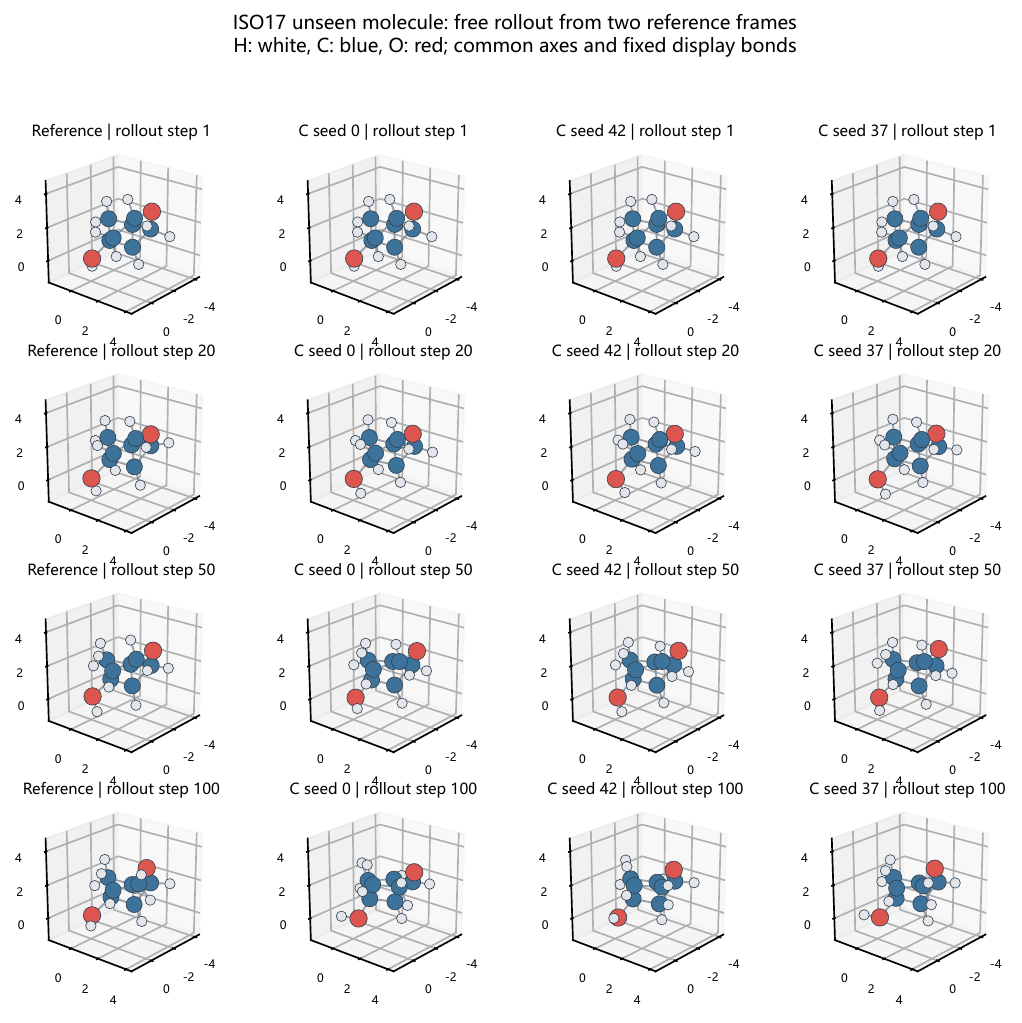}
\caption{ISO17 molecular rollout for independent training seeds 0, 42, and 37. Columns correspond to steps 1, 20, 50, and 100. Reference and predicted conformations use common coordinate limits to compare geometric evolution across seeds.}
\label{fig:sup_iso_rollout}
\end{figure}

\FloatBarrier

\section*{Declaration of generative AI and AI-assisted technologies in the writing process}
During the preparation of this work, the author(s) used ChatGPT, Gemini, and DeepSeek in order to polish the language, improve the readability of the manuscript and the presented code, provide revision suggestions, and check grammar. After using these tools/services, the author(s) reviewed and edited the content as needed and take(s) full responsibility for the content of the publication.

\bibliographystyle{elsarticle-harv}
\bibliography{references}

\end{document}